%% file: main.tex
\pdfoutput=1

\documentclass[10pt,twocolumn,letterpaper]{article}

\usepackage[pagenumbers]{cvpr} %

\input{preamble}

\definecolor{cvprblue}{rgb}{0.21,0.49,0.74}
\usepackage[pagebackref,breaklinks,colorlinks,allcolors=cvprblue]{hyperref}

\def\confName{CVPR}
\def\confYear{2027}

\title{\papername{}: Metric World Mapping on Maps}

\author{
Hengyi Wang$^{1\star}$ \quad
Leonard Bruns$^{2}$ \quad
Axel Barroso-Laguna$^{2}$ \quad
Alan Savio Paul$^{2}$ \quad
Shuai Chen$^{2}$ \\
Tommaso Cavallari$^{2}$ \quad
Victor Adrian Prisacariu$^{2,3}$ \quad
Eric Brachmann$^{2}$ \\[1mm]
{\normalsize $^{1}$University College London \qquad
$^{2}$Niantic Spatial \qquad
$^{3}$University of Oxford} \\[0.5mm]
{\small \url{https://nianticspatial.github.io/mom}}
}

\begin{document}
\twocolumn[{%
    \renewcommand\twocolumn[1][]{#1}%
    \maketitle
    \centering
    \vspace{-0.9cm}
    \input{fig/teaser}
    \vspace{0.4cm}
}]
{\renewcommand{\thefootnote}{$\star$}\begin{NoHyper}\footnotetext{Work done during an internship at Niantic Spatial.}\end{NoHyper}}
\def\endabstract{}   %
\input{sec/0_abstract}
\input{sec/1_intro}
\input{sec/2_rw}
\input{sec/3_method}
\input{sec/4_exp}
\input{sec/5_con}
\input{sec/X_suppl}
{
    \small
    \bibliographystyle{ieeenat_fullname}
    \bibliography{main}
}

\end{document}

%% file: preamble.tex
\def\papername{MoM}

\usepackage{placeins}
\usepackage[dvipsnames]{xcolor}

\definecolor{firstplace}{rgb}{0.56, 0.78, 0.58}
\definecolor{secondplace}{rgb}{0.9, 1.0, 0.9} %
\definecolor{thirdplace}{rgb}{1.0, 1.0, 0.8}

\definecolor{papercolor}{rgb}{0.988, 0.549, 0.012}

\usepackage{tikz}
\usetikzlibrary{calc}
\usetikzlibrary{backgrounds}

\usepackage{graphicx}
\usepackage{multirow}
\usepackage{array}
\usepackage{makecell}
\usepackage{tabularx}
\usepackage{booktabs}
\usepackage{colortbl}
\usepackage{pifont}
\usepackage{tensor}

\usepackage{amsmath}
\usepackage{amssymb}

\usepackage{url}

\newcommand{\fW}{{\mathcal{W}}}  %
\newcommand{\fS}{{\mathcal{S}}}  %
\newcommand{\fC}{{\mathcal{C}}}  %

\def\gL{{\mathcal{L}}}

%% file: fig/teaser.tex
\vspace{1mm}
\includegraphics[width=\linewidth,trim=0 220 0 120,clip]{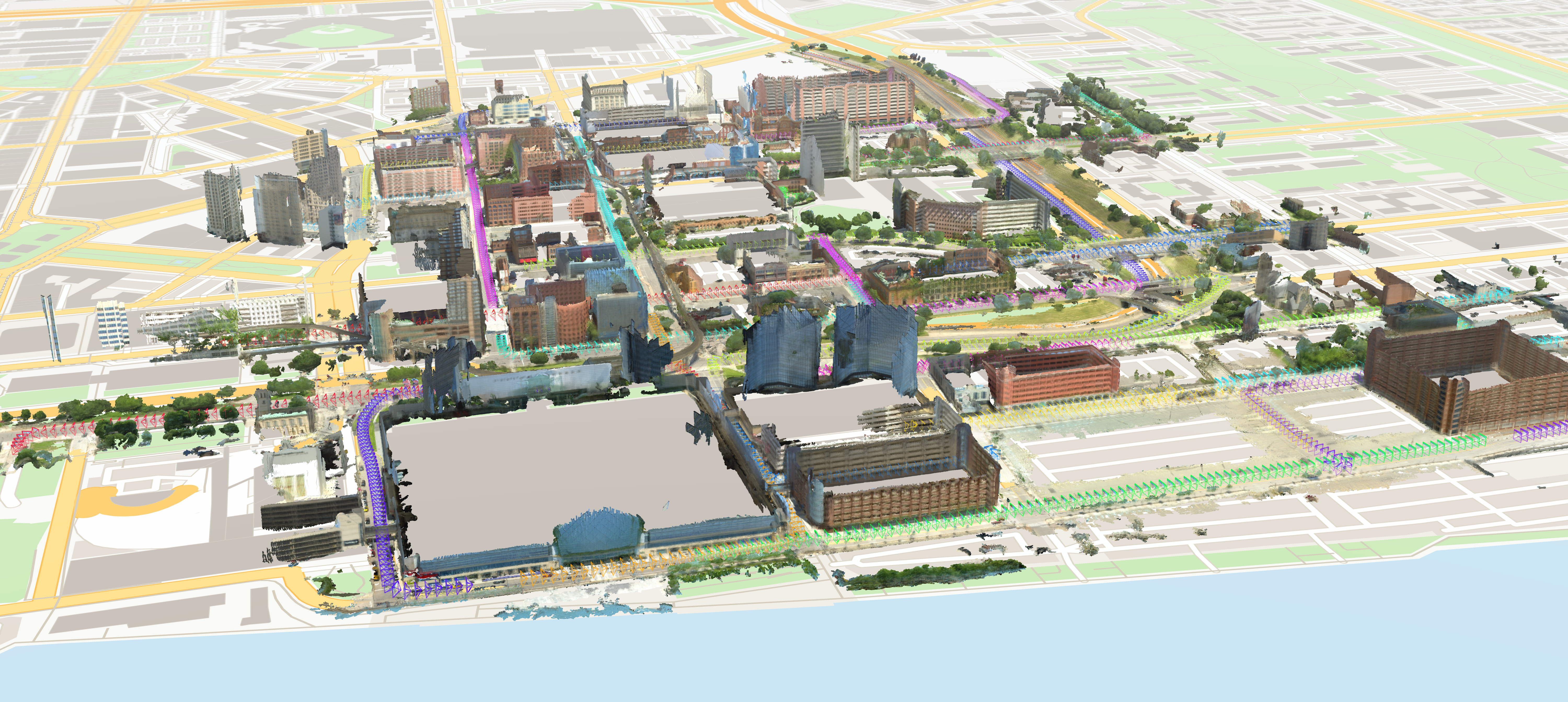}
\vspace{-5mm}
{\captionsetup{hypcap=false}\captionof{figure}{\textbf{Overview.}  \papername{} achieves large-scale, gravity-aligned, metric-scale, and geo-referenced dense 3D mapping and localization by grounding the reconstruction onto 2D standard-definition maps. Here we show that, given initial coordinates, 28 independent mapping sessions (color-coded) naturally sit on the 2D maps and form a coherent metric-scale 3D city model without cross-sequence alignment.}}

%% file: sec/0_abstract.tex
\begin{abstract}
Large-scale localization and mapping with monocular SLAM inherently suffers from accumulated drift and scale ambiguity without loop closures, while localization against pre-built 3D maps is prohibitively expensive to scale. In this paper, we introduce \papername{}, a framework that leverages standard-definition 2D street maps as a universal geometric and metric prior to ground 3D reconstruction. At its core, it is a multi-view transformer that jointly predicts gravity-aligned metric 3D geometry and 3-DoF map localization volumes from images and 2D map tiles. To train our model at scale, we develop a pseudo ground-truth pipeline that fuses neural map matching with SfM poses to correct GPS noise. For large-scale online mapping, we formulate a submap-based pose graph optimization with a max-mixture model to dynamically resolve perceptual ambiguities in map localization. Experiments demonstrate that \papername{} achieves state-of-the-art large-scale metric tracking and reconstruction, eliminating horizontal drift without loop closures.
\end{abstract}

%% file: sec/1_intro.tex
\section{Introduction}
\label{sec:intro}

In 1865, London introduced what is still the world's most demanding navigation test: ``The Knowledge''. To pass the exam and become a licensed London black cab driver, one must memorize over 20,000 streets and landmarks within six miles of Charing Cross on the map, learning to localize and navigate the city without relying on any modern navigation devices. Human drivers achieve this by combining their own sense of ego-motion with an abstract 2D street map held in memory, matching what they see against the layout to know exactly where they are.

Modern autonomous systems typically rely on GNSS for navigation and global localization. In urban areas, satellite signals are frequently degraded by severe blockage and multi-path reflections. Navigation without a reliable GNSS exposes a dilemma in existing solutions. On one hand, visual SLAM can accurately estimate local camera ego-motion, but inherently suffers from accumulated drift and scale ambiguity in the absence of loop closures. On the other hand, visual localization estimates poses by matching query images against a pre-built map, such as sparse point clouds. While effective, building and maintaining such high-definition 3D maps at city scale is notoriously expensive, leaving the vast majority of the world uncovered.

Yet a London cab driver never needed a 3D model of the city. They can learn from standard-definition 2D maps and pair them with their own sense of motion. Today, free and open platforms such as OpenStreetMap provide this exact 2D road map with global coverage. In this paper, we show that a single camera can navigate the same way. We present \papername{}, a framework that grounds monocular visual odometry and dense 3D reconstruction onto standard-definition 2D maps. Given only an initial starting position, our system achieves large-scale, geo-referenced tracking and metric mapping across kilometer-scale city environments, without requiring prior 3D maps. Because map localization provides global references independent of camera ego-motion estimation from visual odometry, our system naturally eliminates horizontal drift without loop closures.

To build this system, we first develop a multi-view transformer that unifies feed-forward 3D reconstruction~\cite{wang2024dust3r,wang2025spann3r,wang2025vggt} and 2D map-based localization~\cite{sarlin2023orienternet,tirado2026autocompass}. Given multi-view images and 2D map tiles, our model jointly predicts 6-DoF camera poses, depth, gravity, metric scale, and 3-DoF map localization volumes. Training such a model at scale requires abundant geo-referenced data. While crowd-sourced platforms such as Mapillary~\cite{mapillary} provide rich real-world videos, consumer-grade GPS tags are heavily corrupted by multipath errors and systematic offsets. To address this, we design an automated pseudo-ground-truth generation pipeline that combines accurate relative poses from SfM with map localization to produce accurate geo-referenced trajectories for training our model.

In real-world scenarios, 2D map localization often suffers from ambiguity due to perceptual aliasing and occlusions. This can lead to uninformative distributions or confidently wrong predictions, resulting in catastrophic tracking failures for large-scale mapping. To address this, we formulate large-scale tracking and mapping using submap-based pose graph optimization. Within each submap, we fuse multi-frame map localization volumes using predicted gravity-aligned metric relative poses, and model the map constraints using a max-mixture formulation with a null hypothesis~\cite{olson2013maxmixture}. This allows our pose graph optimization to reject map localization when it is uninformative, or select alternative candidate peaks depending on their agreement with relative poses between submaps. In this way, our system achieves robust large-scale geo-referenced camera tracking and metric 3D mapping across kilometer-scale trajectories while preventing horizontal drift. We further show that our system can easily be extended to other sensors, including stereo cameras, IMU, and GPS. Experimental results on various benchmarks show that \papername{} achieves state-of-the-art results in metric geometry estimation, map localization, and large-scale mapping across diverse camera trajectories. We summarize our \textbf{contributions}:

\begin{itemize}[noitemsep]
    \item We propose a feed-forward model for gravity-aligned metric-scale 3D reconstruction and map localization.
    \item We develop a geo-referenced pseudo-ground truth generation pipeline to replace noisy GPS-derived ground truth for training our model at scale.
    \item We build a pipeline to extend our feed-forward model to perform large-scale online metric mapping. We further show our pipeline can incorporate more modalities, including stereo cameras, IMU, and GPS.
\end{itemize}

%% file: sec/2_rw.tex
\section{Related Work}

\subsection{3D Geometric Foundation Models}

Recently, DUSt3R~\cite{wang2024dust3r} introduced feed-forward 3D reconstruction by regressing dense pointmaps directly from uncalibrated image pairs. 
This formulation has inspired a series of 3D foundation models that reconstruct scenes from multiple images online~\cite{wang2025spann3r,wang2025cut3r,cabon2025must3r,chen2026lingbotmap,lin2026scal3r,han2026revisiting} or offline~\cite{wang2025vggt,wang2025pi3,yang2025fast3r,wang2026vggtomega,lin2025depthanything3,kwak2026solv3r,burzio2026deja,jiang2026geoweaver,gao2026more}. 
Other works adapt this formulation to monocular depth estimation~\cite{wang2025moge,kaye2025dualpm,yu2026vigeo}, dynamic scenes~\cite{jiang2025geo4d,wang2025cut3r,jin2025stereo4d}, or multi-modal inputs~\cite{jang2025pow3r,keetha2025mapanything,lozano2026vi3}. 
Because these models typically predict geometry up to an unknown scale, recent methods try to recover metric scale by regressing metric pointmaps~\cite{leroy2024mast3r,keetha2025mapanything,wang2025cut3r} or metric scale factors~\cite{wang2026amb3r,wang2026moge,xiangli2026wildmoge}. However, due to the inherent ambiguity of this task, their metric-scale predictions often suffer from temporal inconsistency, leading to scale drift for large-scale mapping. In this work, we resolve this ambiguity by grounding reconstruction onto 2D maps, which provide a metric prior for robust large-scale metric mapping.

\input{fig/method}

\subsection{Visual Localization}
\label{sec:rw}

Visual localization aims to localize query images given a map representation. 
Traditional methods leverage sparse 3D point clouds to estimate accurate 6-DoF poses via 2D-3D correspondences~\cite{sarlin2019coarse,pan2024global}. 
To reduce the large memory footprint of point clouds, many works explore compressed map representations, such as meshes~\cite{panek2022meshloc,panek2023visual}, point cloud compression~\cite{sattler2026simple,camposeco2019hybrid,zhou2022geometry}, implicit representations~\cite{shotton2013scorf,brachmann2017dsac,brachmann2023ace,bruns2025ace,brachmann2021dsacstar,brachmann2018dsacpp,brachmann2024acezero,chen2024marepo,wang2024glace}, or posed images~\cite{dong2025reloc3r,barroso2026fastforward,zhou2020learn,panek2026guide}. 
While effective, these approaches still require pre-building the map via Structure-from-Motion~\cite{schonberger2016colmap}, which is expensive and difficult to scale globally. 
To avoid building 3D maps, another line of work uses satellite imagery to estimate 3-DoF poses under a planar world assumption~\cite{hu2018cvmnet,shi2019spatial,zhu2021vigor,shi2020looking,sarlin2023snap}. 
However, high-resolution satellite images are expensive to capture and often not freely accessible. 
An alternative line of work instead turns to standard-definition (SD) road maps, such as OpenStreetMap (OSM), which are free and globally available~\cite{sarlin2023orienternet,tirado2026autocompass,liao2026osmloc}. 
Inspired by this line of work, we ground our feed-forward model on OSMs for large-scale geo-referenced metric 3D tracking and mapping.

\subsection{Visual Odometry and SLAM}

Visual odometry and SLAM aim to perform real-time tracking of 6-DoF camera ego-motion. Classic visual SLAM relies on feature matching~\cite{mur2015orb,davison2007monoslam,teed2021droidslam} or optimizing photometric consistency across raw pixels~\cite{forster2014svo,engel2014lsd}. Recent approaches explore neural representations~\cite{sucar2021imap,zhu2022nice,wang2023coslam,matsuki2024monogs,yugay2023gaussianslam,alzugaray2025aceslam}, integrate 3D foundation models~\cite{murai2025mast3rslam,maggio2025vggtslam,wang2026amb3rslam}, or pure feed-forward approaches~\cite{wang2025spann3r,chen2026lingbotmap,cabon2025must3r,wang2026amb3r}. However, because all these methods rely purely on ego-motion estimation, they inevitably suffer from accumulated drift in the absence of loop closures. To eliminate drift, some approaches~\cite{lothe2009georefslam,lothe2010locslam} incorporate external 3D prior maps that are expensive to build and maintain. Alternatively, leveraging 2D road maps was explored over a decade ago~\cite{brubaker2013lost,floros2013openstreetslam}. However, these early methods relied on snapping trajectories onto road centerlines, which restricted them to vehicles and required long driving paths to resolve geometric ambiguities. In this work, we revisit this decade-old concept through modern 3D geometric foundation models, grounding tracking and dense mapping directly on 2D map tiles for arbitrary trajectories without centerline constraints.

%% file: fig/method.tex
\begin{figure*}[t]
    \centering
    \includegraphics[width=\textwidth]{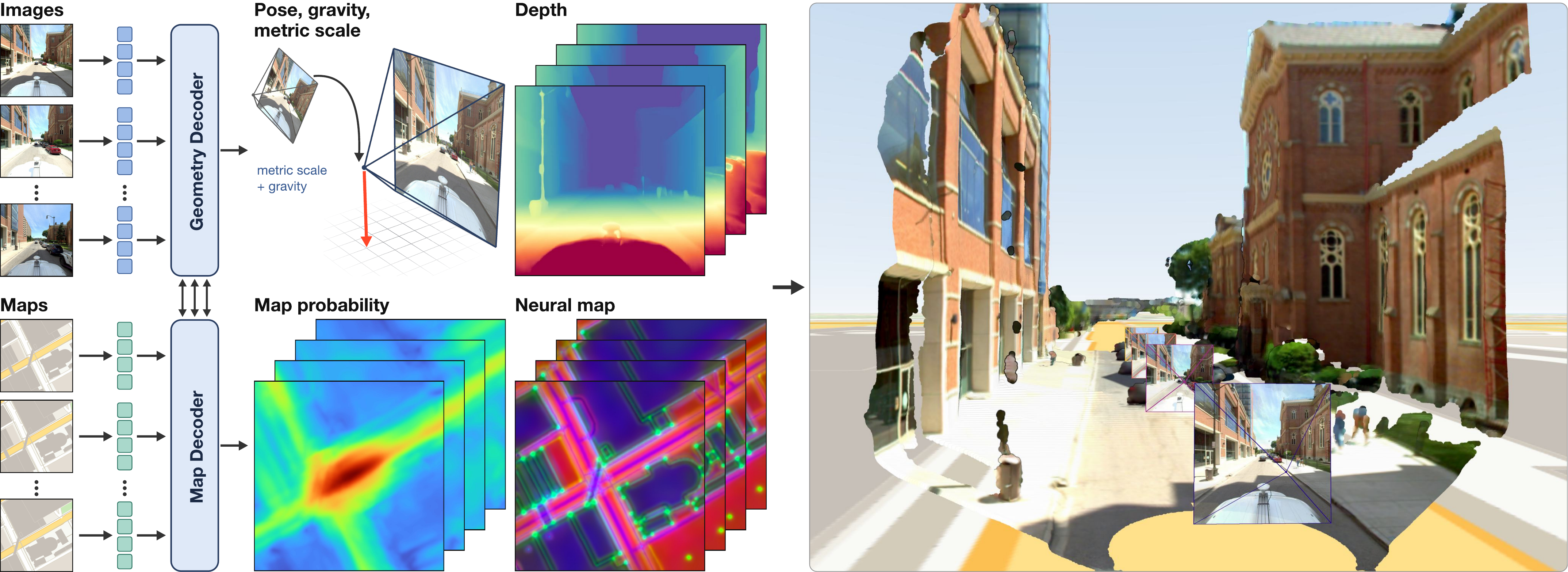}
     \vspace{-4.5mm}
    \caption{\textbf{Overview of Our Model.} Given multi-view images and corresponding 2D map tiles, our feed-forward model unifies 3D reconstruction and map localization. We build upon a frozen multi-view transformer~\cite{wang2026vggtomega} and introduce a trainable map branch that exchanges visual and map cues via cross-attention. The network jointly predicts gravity-aligned 6-DoF camera poses, metric scale factor, depth, and 3-DoF map localization probability volumes, which can be further refined by a neural map matcher.} 
    \label{fig:overview}
\end{figure*}

%% file: sec/3_method.tex
\section{Problem Formulation}

Given a monocular video stream $\mathcal{I} = \{ I_t \}_{t=0}^T$, a publicly available 2D standard-definition (SD) street map $\mathcal{M}$ (e.g., OpenStreetMap or GoogleMap), and an initial position prior $\mathbf{p}_{\mathrm{init}} \in \mathbb{R}^2$ from either a GPS reading or a user map click, our goal is to perform large-scale geo-referenced 6-DoF camera tracking and dense metric 3D reconstruction:
\begin{equation}
    \big\{ (\mathbf{T}_t^\fW, \mathbf{D}_t) \big\}_{t=0}^T = f\big( \mathcal{I} \;\big|\; \mathcal{M}, \mathbf{p}_{\mathrm{init}} \big),
    \label{eq:global_formulation}
\end{equation}
where camera parameters $\mathbf{T}_t^\fW\in \mathbb{R}^9$~\cite{wang2026vggtomega} and the depth $\mathbf{D}_t \in \mathbb{R}^{H \times W}$ are both in metric scale, expressed in the global East-North-Up (ENU) world frame $\mathcal{W}$.

\section{Map-based Localization and Reconstruction}

To achieve this goal, we first design a base model that can perform localization and reconstruction given images and the SD map. In contrast to previous methods that perform single-image localization using ground-truth intrinsics and gravity~\cite{sarlin2023orienternet,tirado2026autocompass}, we leverage a transformer-based model $g_\theta$ to jointly perform map localization and 3D reconstruction from multi-view images and their corresponding map tiles:
\begin{equation}
    \big\{ (\tensor*{\mathbf{T}}{^{\fS}_{j}}, \tensor*{\mathbf{D}}{_{j}}, \tensor*{\mathbf{g}}{^\fS_{j}}, \tensor*{s}{_{j}}, \tensor*{\mathbf{V}}{_{j}}) \big\}_{j=0}^{N-1} = g_\theta\big( \{ (\tensor*{I}{_j}, \tensor*{M}{_j}) \}_{j=0}^{N-1} \big),
    \label{eq:base_model}
\end{equation}
\noindent
where $M_j\in\mathbb{R}^{H_\mathrm{m} \times W_\mathrm{m}}$ is a 2D map tile. For each frame, $g_\theta$ predicts the camera parameters $\mathbf{T}_j^\fS$, depth $\mathbf{D}_j$, and gravity $\mathbf{g}_j^\fS \in \mathbb{S}^2$ in the local coordinate frame $\fS$, alongside the log metric scale $s_j \in \mathbb{R}$ and a 3-DoF localization volume $\mathbf{V}_j \in \mathbb{R}^{H_\mathrm{m} \times W_\mathrm{m} \times K}$, which represents the probability distribution over the 2D position and $K$ heading bins on the map tile.

\subsection{Model Design}

We leverage a frozen multi-view transformer~\cite{wang2026vggtomega} and introduce a trainable map branch. A small DINOv3 encoder~\cite{simeoni2025dinov3} first tokenizes each map tile $M_j$ into map tokens $\mathbf{z}_j^\mathrm{m}$. At selected decoder layers, the geometry tokens $\mathbf{z}_j^\mathrm{g}$ and map tokens $\mathbf{z}_j^\mathrm{m}$ interact via frame-wise cross-attention (CA):
\begin{equation}
\begin{aligned}
    \tilde{\mathbf{z}}_j^\mathrm{m} &= \mathrm{CA}\big(\mathbf{z}_j^\mathrm{m}, \mathbf{z}_j^\mathrm{g}\big), \\
    \tilde{\mathbf{z}}_j^\mathrm{g} &= \mathrm{Lin}_0\Big(\mathrm{CA}\big(\mathbf{z}_j^\mathrm{g}, \tilde{\mathbf{z}}_j^\mathrm{m}\big)\Big) + \mathbf{z}_j^\mathrm{g}.
\end{aligned}
\label{eq:bridge}
\end{equation}
\noindent
where $\mathrm{Lin}_0$ denotes a zero-initialized linear layer~\cite{zhang2023controlnet}. In this way, visual observations are written into map tokens to identify visual landmarks for localization, while map structural priors are written back into the geometry decoder to improve its metric geometry estimation. After the geometry decoder, we attach two lightweight MLP heads to predict the gravity direction $\mathbf{g}_j^\fS$ and log metric scale $s_j$. 

For map localization, a map decoder with alternating attention~\cite{wang2025vggt} and a DPT head~\cite{ranftl2021dpt} decode the map tokens into a position logit $a_j(\mathbf{x})$ for every map pixel $\mathbf{x}$ and a heading logit $b_j(c, r)$ for every map patch $c$ and yaw bin $r$, which form the 3-DoF posterior
\begin{equation}
    \mathbf{V}_j(\mathbf{x}, r) = \frac{1}{Z_j} \exp\big( a_j(\mathbf{x}) + b_j(c(\mathbf{x}), r) \big),
    \label{eq:joint_v2}
\end{equation}
where $Z_j$ is the normalization factor. While this decoder provides robust multi-frame map localization, we additionally train a lightweight neural map matching head~\cite{sarlin2023orienternet,tirado2026autocompass} to further sharpen the posterior for sub-meter precision in both single- and multi-frame localization (see Appendix).

\input{fig/pgt}

\subsection{Pseudo Geo-Referenced Ground Truth}
Our model requires geo-referenced poses as the ground truth for supervision. While crowd-sourced platforms such as Mapillary~\cite{mapillary} provide abundant real-world videos with SfM reconstructions at scale, their geo-registration relies on consumer-grade GPS tags that are severely corrupted by multipath errors and systematic offsets~\cite{tirado2026autocompass}, which would inject offsets into the learned model.

To overcome this, we design a pseudo ground-truth generation pipeline that fuses map localization probability volumes of a state-of-the-art neural map matcher~\cite{tirado2026autocompass} with accurate SfM poses. Furthermore, many Mapillary sequences are captured by $360^\circ$ panoramic cameras that provide omnidirectional visual context. We exploit this by extracting multiple directional perspective crops, which naturally come with known relative poses that help resolve visual ambiguities. We validate our pseudo ground truth on the survey-grade MPMP benchmark~\cite{mapillary} with centimeter-level RTK ground truth. As shown in \cref{fig:pgt}(a), fusing multiple frames rapidly reduces the median position error to sub-meter level, with multi-crop approaches converging substantially faster than front-facing alone. \cref{fig:pgt}(b) shows that the mean errors along both east and north directions center tightly around zero, indicating negligible systematic offset. This produces accurate supervision for training our model at scale.

\subsection{Training}
We supervise the reconstruction with the camera, depth, and point losses of VGGT-$\Omega$~\cite{wang2026vggtomega}, the localization volume with the region-mass loss of AutoCompass~\cite{tirado2026autocompass}. In addition, we supervise gravity with a chordal loss and log metric scale with an $\ell_1$ loss. We thus optimize:
\begin{equation}
    \gL = \gL_{\mathrm{cam}} + \gL_{\mathrm{depth}} + \gL_{\mathrm{point}} + \gL_{\mathrm{grav}} + \gL_{\mathrm{scale}} + \gL_{\mathrm{loc}}.
    \label{eq:loss}
\end{equation}
We train our model using a mixture of data from Mapillary~\cite{mapillary} and our own simulation of CARLA~\cite{do2017carla}, which consists of over 40k scenes and 700k frames after filtering.

\noindent
\textbf{Map Tile Sampling.} Our model takes as input map tiles centered on a noisy position prior. We find that using independent uniform noise for each map tile, as in single-image localization~\cite{tirado2026autocompass}, leaks the ground-truth position to a multi-view geometric foundation model. Thus, we primarily model the tile centers as a temporally correlated OU process~\cite{uhlenbeck1930ou} to mimic real-world GPS noise~\cite{niu2014gnssnoise}.

\input{fig/ambiguity}

\section{Large-Scale Mapping on Maps}
\label{sec:vmo_operator}

To enable our feed-forward model to map video with any number of frames, we reconstruct overlapping submaps using $g_\theta$ and optimize their global placement in a pose graph.

\subsection{Local Submap Reconstruction}

Each submap contains $N$ frames, with half of them overlapping with consecutive submaps. The map tile of each frame is centered on the position estimated from a constant velocity assumption. After feed-forward reconstruction and map localization of the submap $i$, we level its camera poses $\mathbf{T}_j^\fS$ with the gravity $\mathbf{g}_j^\fS$ and project them onto the ground plane, which gives the planar pose $\tau_{ij} \in \mathrm{SE}(2)$ of each frame $j$ relative to the first frame. We freeze this local reconstruction and optimize its $\mathrm{Sim}(2)$ pose in the world, $\xi_i = (\mathbf{p}_i, \phi_i, s_i)$, i.e., its world position, heading, and log metric scale.

\subsection{Global Submap Localization} 

For each new submap, our system has two ways of localizing it in the world frame: \textit{i) Local ego-motion estimation}, which accurately estimates relative poses between submaps, but accumulates drift; \textit{ii) Map localization}, which provides drift-free global references independent of ego-motion, but can fail in ambiguous cases. To bring the best of both worlds, we build a pose graph with max-mixture~\cite{olson2013maxmixture} over a sliding window of submaps and minimize:
\begin{equation}
\{\xi_i^*\} = \operatorname*{arg\,min}_{\{\xi_i\}} \; E_{\mathrm{init}}+E_{\mathrm{ego}}+E_{\mathrm{scale}}+E_{\mathrm{map}}.
\label{eq:vmo_op_energy}
\end{equation}
\noindent
The initialization term $E_{\mathrm{init}} = \| \mathbf{p}_0 - \mathbf{p}_{\mathrm{init}} \|^2_{\Sigma_{\mathrm{init}}}$ anchors the first submap position using $\mathbf{p}_{\mathrm{init}}$ with prior covariance $\Sigma_{\mathrm{init}}$ from either a noisy GPS measurement or a user click.
When a new submap comes in, we can estimate the relative pose via overlapping frames and use it for localization:
\begin{equation}
    E_{\mathrm{ego}} = \sum_i \big\| \xi_i \ominus (\xi_{i-1} \oplus \Delta\hat{\xi}_i) \big\|^2_{\Sigma_i},
    \label{eq:vmo_op_odo}
\end{equation}
where $\Sigma_i$ is the covariance derived from overlap residuals. To ensure the localization via ego-motion estimation is in metric scale, we combine the metric scale factor prediction of each submap $\hat{s}_i$ with a scale bias $s_b$: 

\begin{equation}
    E_{\mathrm{scale}} = \sum_i \big\| s_i - \hat{s}_i + s_b \big\|^2_{\Sigma_s}.
    \label{eq:vmo_op_scale}
\end{equation}

\noindent
To prevent scale drift on straight roads, we keep $s_b$ fixed during pose graph optimization and update it via a running average across optimized submaps.

\noindent
\textbf{Map Localization with Max-Mixture.} Map localization usually contains ambiguity due to symmetric roads, repetitive layouts, or occlusions. Under degraded views (e.g., looking at the ground), the model can output sharp but wrong peaks or uninformative predictions (\cref{fig:ambiguity}). This can lead to irreversible tracking failure. To address this, we first fuse the $N$ per-frame probability volumes into the submap reference frame using the predicted relative poses:

\begin{equation}
    \bar{\mathbf{V}}_i(\mathbf{p}, \phi) \propto \prod_{j=0}^{N-1} \mathbf{V}_j\big( \tilde{\xi}_i \oplus \tau_{ij} \big)^{1/N},
    \label{eq:vmo_op_fuse}
\end{equation}
where $\tilde{\xi}_i = (\mathbf{p}, \phi, \tilde{s}_i)$ is a candidate submap pose whose scale $\tilde{s}_i$ is predicted from the previous submap through visual odometry. Instead of keeping only the highest peak, we extract the top-$M$ peaks, each with a pose $\hat{\xi}_i^m$, covariance $\Sigma_i^m$ and probability mass $\pi_i^m$, and add a null hypothesis ($m=0$) to form a max-mixture~\cite{olson2013maxmixture}:

\begin{equation}
    E_{\mathrm{map}} = \sum_i \min_{m \geq 0} \Big[ \rho\big(\| \xi_i \ominus \hat{\xi}_i^m \|^2_{\Sigma_i^m}\big) - 2 \log \pi_i^m \Big],
    \label{eq:vmo_op_map}
\end{equation}
where $\rho$ is the Huber loss. The null hypothesis ($m=0$) has no residual, and its weight $\pi_i^0$ is the mass at the median probability of valid cells in $\bar{\mathbf{V}}_i$. When all candidates have large residuals or the probability volume is uninformative, the optimizer can choose the null hypothesis to seamlessly discard map localization and rely on ego-motion estimation.

\input{tab/kitti}

\input{tab/lamaria}

\subsection{Versatile Modalities}

\noindent
\textbf{Stereo Cameras.} With a calibrated stereo rig, we input both images and fuse their probability volumes via extrinsic calibration. To constrain the metric scale, we track sparse feature points across frames~\cite{zhao2023aliked,lindenberger2023lightglue} and minimize reprojection errors of triangulated 3D points. To handle stereo yaw misalignments that bias scale estimation, 
we jointly calibrate a global disparity offset online within the pose graph.

\noindent
\textbf{IMU.} When an IMU is available, we fuse its gravity estimation with our predicted gravity to level the submap. This can effectively reduce the vertical drift of our system.

\noindent
\textbf{GPS.} With GPS, we model its position as a unary factor weighted by its reported accuracy. To prevent multipath errors from corrupting tracking, we formulate it as a max-mixture with a null hypothesis to reject outliers.

%% file: fig/pgt.tex
\def\pgtv{geom_a40}
\newif\ifpgtgeom
\def\pgtvnogeom{nogeom}
\ifx\pgtv\pgtvnogeom\pgtgeomfalse\else\pgtgeomtrue\fi
\begin{figure}[t]
    \centering
    \newlength{\pgtgap}\setlength{\pgtgap}{0.01219\columnwidth}
    \newlength{\pgtplotw}\setlength{\pgtplotw}{0.39619\columnwidth}
    \newlength{\pgtimgw}\setlength{\pgtimgw}{\dimexpr(\columnwidth-\pgtplotw-2\pgtgap)/2\relax}
    \newlength{\pgthdr}\setlength{\pgthdr}{0.036571\columnwidth}
    \newlength{\pgtabgap}\setlength{\pgtabgap}{0.030476\columnwidth}
    \newlength{\pgthdrgap}\setlength{\pgthdrgap}{0.0060952\columnwidth}
    \mbox{%
        \begin{minipage}[b]{\pgtplotw}\offinterlineskip\setlength{\parskip}{0pt}%
            \includegraphics[width=\pgtplotw]{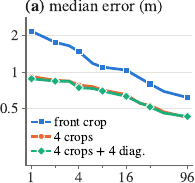}\par\vspace{\pgtabgap}%
            \makebox[\pgtplotw][r]{\includegraphics[width=1.04846\pgtplotw]{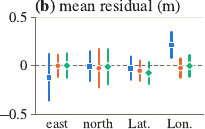}}%
        \end{minipage}\hspace{\pgtgap}%
        \begin{minipage}[b]{\dimexpr2\pgtimgw+\pgtgap\relax}\offinterlineskip\setlength{\parskip}{0pt}%
            \mbox{%
                \parbox[b][\pgthdr][t]{\pgtimgw}{\centering\footnotesize\textcolor[RGB]{208,49,45}{\textbf{GPS GT}}}\hspace{\pgtgap}%
                \parbox[b][\pgthdr][t]{\pgtimgw}{\centering\footnotesize\textcolor[RGB]{27,175,122}{\textbf{Pseudo GT (ours)}}}%
            }\par\vspace{\pgthdrgap}%
            \mbox{%
                \includegraphics[width=\pgtimgw]{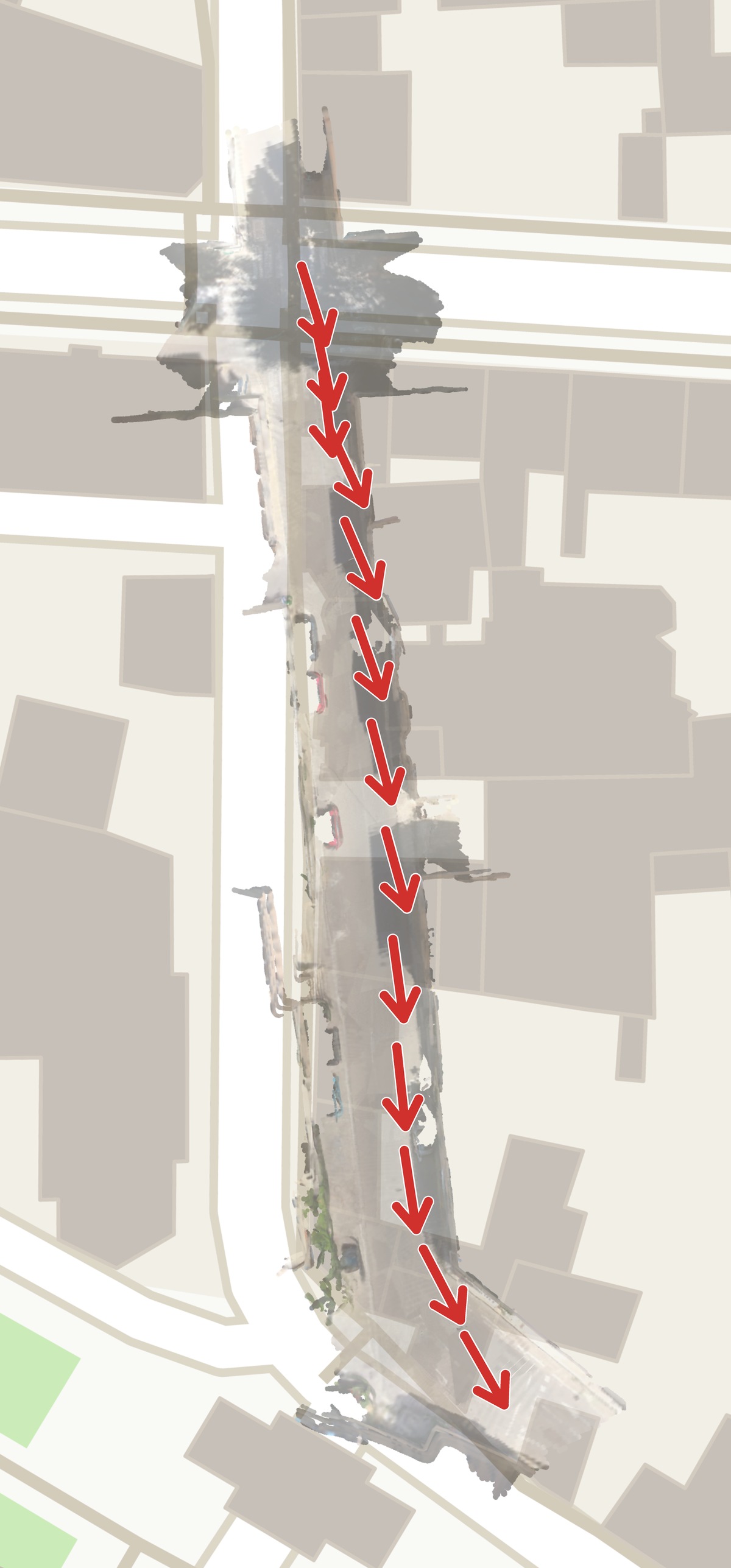}\hspace{\pgtgap}%
                \includegraphics[width=\pgtimgw]{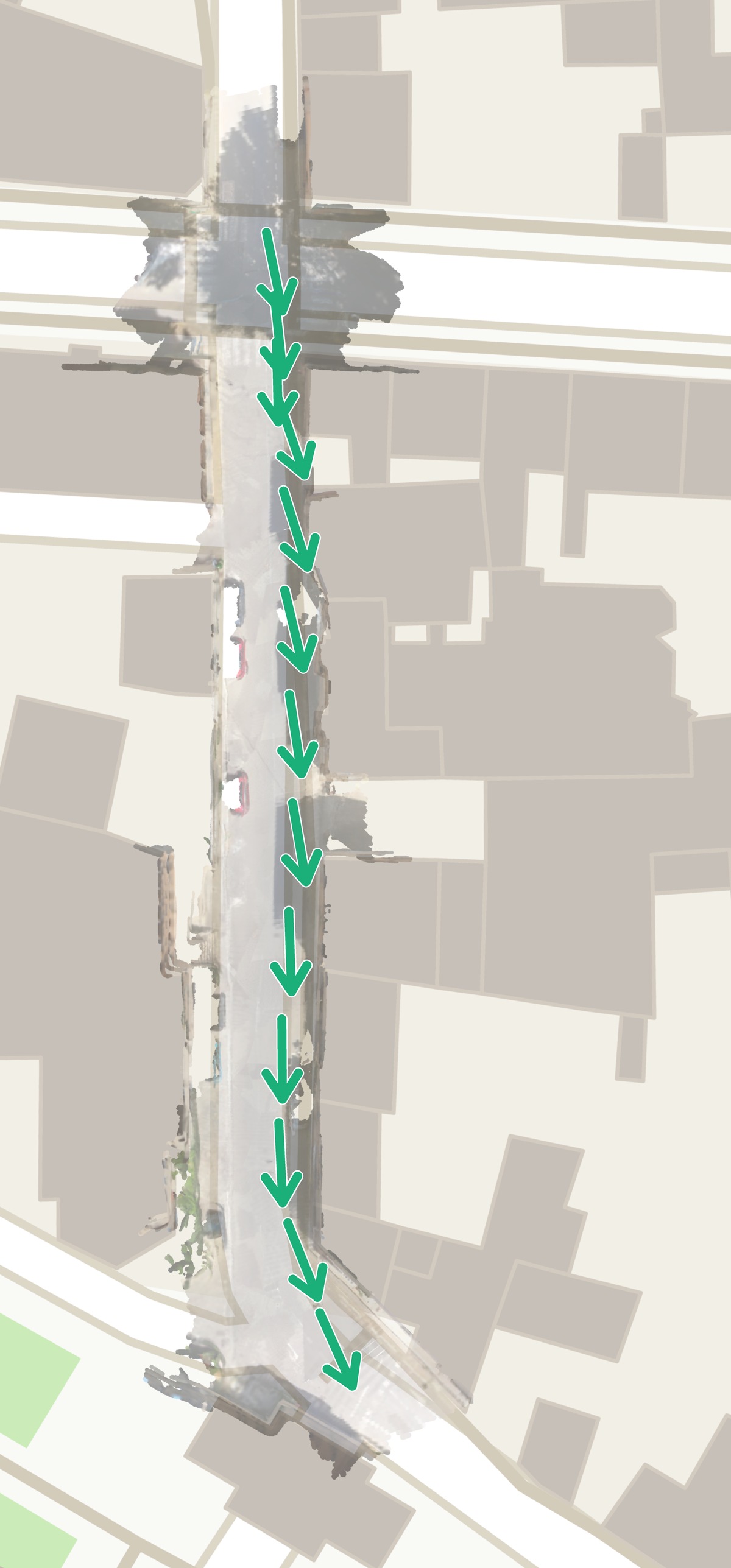}%
            }%
        \end{minipage}%
    }
    \vspace{-5mm}
    \caption{\textbf{Pseudo GT Evaluation.} \textbf{Left:} On the survey-grade MPMP benchmark, (a) multi-frame fusion reduces median error to sub-meter level, and (b) mean residuals center around zero.  \textbf{Right:} Raw GPS (red) suffers from severe multipath offsets, while our pseudo GT (green) cleanly aligns with the street map.}
    \label{fig:pgt}
\end{figure}

%% file: fig/ambiguity.tex
\begin{figure*}[t]
    \centering
    \includegraphics[width=\textwidth]{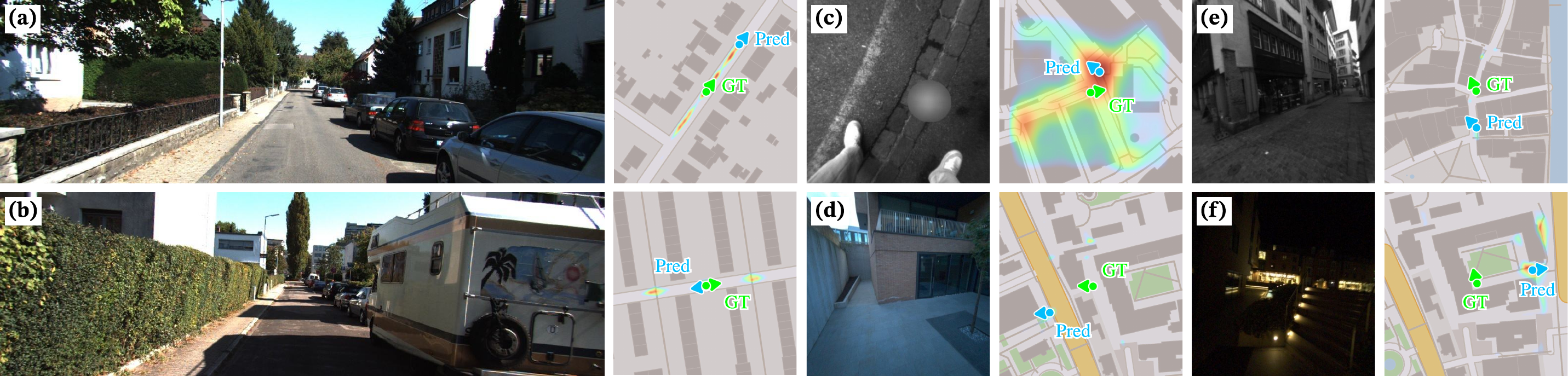}
    \vspace{-5mm}
    \caption{\textbf{Ambiguity in Map Localization.} Under degraded views or similar structures in 2D street maps, our model can output plausible but completely wrong predictions.}
    \vspace{-1mm}
    \label{fig:ambiguity}
\end{figure*}

%% file: tab/kitti.tex
\begin{table*}[htbp]
\centering
\colorlet{secolor}{lightgray}
\newcommand{\se}{\color{secolor}}
\providecommand{\cmark}{\ding{51}}
\providecommand{\xmark}{\ding{55}}

\setlength{\tabcolsep}{3pt}
\caption{\textbf{Comparison of ATE [m]$\downarrow$ on KITTI.} As KITTI does not release geo-referencing for seq-03, we supply our own ground truth by registering its LiDAR scans to public survey data. Loop closure (LC) is used to correct the vertical drift.}
\vspace{-2mm}
\label{tab:kitti_pose}
\resizebox{\textwidth}{!}{
\begin{tabular}{ll|cc|@{\hspace{6pt}}c@{\hspace{6pt}}|ccccccccccc}
\toprule
\multirow{2}{*}{\textbf{Category}} & \multirow{2}{*}{\textbf{Method}} & \multirow{2}{*}{\textbf{Metric}} & \multirow{2}{*}{\textbf{LC}}
& \multirow{2}{*}{\textbf{Avg.}} & {00} & {01} & {02} & {03} & {04} & {05} & {06} & {07} & {08} & {09} & {10} \\
& & & &
& \small 4.5k/3.7km & \small 1.1k/2.5km & \small 4.7k/5.1km & \small 0.8k/0.6km & \small 0.3k/0.4km
& \small 2.8k/2.2km & \small 1.1k/1.2km & \small 1.1k/0.7km & \small 4.1k/3.2km
& \small 1.6k/1.7km & \small 1.2k/0.9km \\

\midrule
\multirow{4}{*}{Offline}
& Scal3R~\cite{xie2026scal3r}
& \xmark & \cmark & 14.55 & 4.30 & 45.29 & 42.06 & 3.36 & 1.74 & 3.30 & 2.49 & 2.03 & 36.69 & 12.32 & 6.46 \\
& Glob3R~\cite{deng2026glob3r}
& \xmark & \cmark & 13.21 & 2.77 & 53.12 & 30.10 & 1.53 & \textbf{0.75} & 2.80 & 2.67 & 1.77 & 32.76 & 5.51 & 11.51 \\
& DA3-Long~\cite{lin2025depthanything3}
& \xmark & \cmark & 16.83 & 5.13 & 78.76 & 35.64 & 5.38 & 3.18 & 3.04 & 2.83 & 2.32 & 26.55 & 8.86 & 13.42 \\
& VidMap~\cite{pataki2026vidmap}
& \xmark & \cmark & 31.22 & 3.52 & 257.59 & 23.13 & 2.72 & 1.22 & 3.51 & 7.41 & \textbf{0.76} & 22.36 & 17.50 & 3.71 \\
\midrule
\multirow{8}{*}{\makecell[l]{Online\\(mono)}}
& LingBot-Map~\cite{chen2026lingbotmap}
& \xmark & \xmark & 28.63 & 27.17 & 70.94 & 112.02 & 2.02 & 1.36 & 26.14 & 16.61 & 10.48 & 23.82 & 17.84 & 6.48 \\
& LoGeR \cite{zhang2026loger}
& \xmark & \xmark & 18.65 & 30.47 & 47.91 & 36.32 & 5.38 & 1.95 & 26.34 & 6.60 & 5.55 & 24.41 & 10.12 & 10.11 \\
& AMB3R-SLAM~\cite{wang2026amb3rslam}
& \xmark & \cmark & 13.11 & 3.67 & 55.91 & 31.55 & 4.80 & 2.04 & 2.68 & 3.33 & 1.73 & 23.56 & 9.03 & 5.96 \\
& \textbf{Ours}
& \cmark & \xmark & 4.32 & 4.87 & \textbf{16.68} & 5.54 & \textbf{1.52} & 1.00 & 3.38 & 2.10 & 1.20 & 4.37 & 5.02 & \textbf{1.88} \\
& \quad \se$\hookrightarrow$ $\mathrm{SE}(3)$
&  &  & \se 8.61 & \se 4.87 & \se 63.32 & \se 5.55 & \se 1.64 & \se 1.26 & \se 3.38 & \se 2.10 & \se 1.31 & \se 4.37 & \se 5.04 & \se 1.89 \\
& \textbf{Ours + LC}
& \cmark & \cmark & \textbf{3.32} & \textbf{1.33} & \textbf{16.68} & \textbf{5.04} & \textbf{1.52} & 1.00 & \textbf{0.83} & \textbf{1.58} & 0.85 & \textbf{2.16} & \textbf{3.69} & \textbf{1.88} \\
& \quad \se$\hookrightarrow$ $\mathrm{SE}(3)$
&  &  & \se 7.62 & \se 1.34 & \se 63.32 & \se 5.05 & \se 1.64 & \se 1.26 & \se 0.83 & \se 1.59 & \se 0.99 & \se 2.18 & \se 3.71 & \se 1.89 \\
\midrule
\multirow{5}{*}{\makecell[l]{Online\\(stereo)}}
& AMB3R-SLAM~\cite{wang2026amb3rslam}
& \xmark & \cmark & 12.15 & 2.67 & 56.04 & 29.89 & 2.29 & 0.74 & 1.71 & 3.69 & 1.46 & 23.46 & 5.63 & 6.05 \\
& \textbf{Ours}
& \cmark & \xmark & 2.73 & 4.71 & \textbf{2.59} & 5.05 & \textbf{1.05} & \textbf{0.29} & 3.33 & 1.75 & 0.94 & 4.19 & 4.65 & \textbf{1.41} \\
& \quad \se$\hookrightarrow$ $\mathrm{SE}(3)$
&  &  & \se 2.82 & \se 4.71 & \se 2.60 & \se 5.07 & \se 1.41 & \se 0.79 & \se 3.34 & \se 1.78 & \se 1.09 & \se 4.20 & \se 4.65 & \se 1.41 \\
& \textbf{Ours + LC}
& \cmark & \cmark & \textbf{1.59} & \textbf{0.92} & \textbf{2.59} & \textbf{4.55} & \textbf{1.05} & \textbf{0.29} & \textbf{0.60} & \textbf{0.58} & \textbf{0.43} & \textbf{1.80} & \textbf{3.31} & \textbf{1.41} \\
& \quad \se$\hookrightarrow$ $\mathrm{SE}(3)$
&  &  & \se 1.71 & \se 0.93 & \se 2.60 & \se 4.57 & \se 1.41 & \se 0.79 & \se 0.60 & \se 0.65 & \se 0.69 & \se 1.82 & \se 3.32 & \se 1.41 \\
\bottomrule
\end{tabular}
}
\vspace{-1mm}
\end{table*}

%% file: tab/lamaria.tex
\begin{table}[t]
\centering
\providecommand{\cmark}{\ding{51}}
\providecommand{\xmark}{\ding{55}}
\setlength{\tabcolsep}{2.5pt}
\caption{\textbf{Comparison on LaMAria.} Window-AUC [\%]$\uparrow$ of the translation error following VidMap~\cite{pataki2026vidmap}, and mean ATE [m]$\downarrow$ ($\mathrm{Sim}(3)$/$\mathrm{SE}(3)$-aligned; each recording's ATE capped at 200\,m).}

\vspace{-2mm}
\label{tab:lamaria_pose}
\resizebox{\columnwidth}{!}{
\begin{tabular}{lc@{\hskip 6pt}ccccc@{\hskip 6pt}cc}
\toprule
& & \multicolumn{5}{c}{\textbf{Window-AUC} [\%]$\uparrow$} & \multicolumn{2}{c}{\textbf{ATE} [m]$\downarrow$} \\
\cmidrule(lr){3-7}\cmidrule(lr){8-9}
\textbf{Method} & \textbf{Metric} & 100\,m & 200\,m & 500\,m & 1\,km & Full & $\mathrm{Sim}(3)$ & $\mathrm{SE}(3)$ \\
\midrule
ORB-SLAM3~\cite{campos2021orbslam3} & \xmark & 38.2 & 26.9 & 14.9 & 11.7 & 10.2 & 114.22 & - \\
ORB-SLAM3 + IMU~\cite{campos2021orbslam3} & \cmark & 53.3 & 54.2 & 48.3 & 40.9 & 44.5 & 85.97 & 93.73 \\
VINS-Fusion + IMU~\cite{qin2019vinsfusion} & \cmark & 55.5 & 55.4 & 53.5 & 49.5 & 48.2 & 46.69 & 107.17 \\
LingBot-Map~\cite{chen2026lingbotmap} & \xmark & 13.7 & 15.2 & 16.3 & 19.3 & 21.9 & 91.65 & - \\
AMB3R-SLAM~\cite{wang2026amb3rslam} & \xmark & 77.7 & 71.9 & 60.2 & 50.0 & 47.0 & 42.73 & - \\
VidMap~\cite{pataki2026vidmap} & \xmark & 84.2 & 78.1 & 67.3 & 58.8 & 54.2 & 44.13 & - \\
\textbf{Ours} & \cmark & \textbf{88.1} & \textbf{91.1} & \textbf{94.8} & \textbf{96.5} & \textbf{97.2} & \textbf{2.07} & \textbf{2.08} \\
\midrule
\textbf{Ours + IMU} & \cmark & 88.1 & 91.2 & 95.1 & 97.0 & 97.7 & 1.78 & 1.79 \\
\textbf{Ours + GPS} & \cmark & 89.4 & 92.2 & 95.5 & 97.0 & 97.5 & 1.85 & 1.87 \\
\textbf{Ours stereo} & \cmark & 90.5 & 92.7 & 95.4 & 96.9 & 97.4 & 1.85 & 1.87 \\
\textbf{Ours + GPS + IMU} & \cmark & 89.4 & 92.3 & 95.9 & 97.5 & 97.9 & 1.54 & 1.56 \\
\textbf{Ours stereo + GPS + IMU} & \cmark & \textbf{91.1} & \textbf{93.4} & \textbf{96.2} & \textbf{97.6} & \textbf{98.1} & \textbf{1.43} & \textbf{1.44} \\
\bottomrule
\end{tabular}
}
\vspace{-1mm}
\end{table}

%% file: sec/4_exp.tex
\section{Experiments}

\subsection{Setup}

\noindent
\textbf{Benchmarks.} We evaluate our method on 3 benchmarks that offer geo-referenced poses: KITTI~\cite{geiger2012kitti}, LaMAria~\cite{krishnan2025lamaria}, and Oxford Day and Night~\cite{wang2026oxforddayandnight}. Among those, KITTI and LaMAria provide survey-grade geo-referenced poses. For depth evaluation, we use LiDAR point clouds from KITTI. 

\noindent
\textbf{Baselines.} For large-scale mapping, we compare primarily against online methods: LingBot-Map~\cite{chen2026lingbotmap} and AMB3R-SLAM~\cite{wang2026amb3rslam}. We also compare against VidMap~\cite{pataki2026vidmap}, an SfM method with slow offline optimization. For metric-scale depth estimation, we compare against state-of-the-art feed-forward 3D reconstruction methods, including AMB3R~\cite{wang2026amb3r}, DepthAnything 3~\cite{lin2025depthanything3}, and WildMoGe~\cite{xiangli2026wildmoge}. For map-based visual localization, we compare against AutoCompass~\cite{tirado2026autocompass}, a state-of-the-art neural map matcher.

\newcommand{\tdchunkdir}{chunk_views_fill3}
\newcommand{\tdnchunk}{3}
\input{fig/topdown_stack}

\input{tab/oxford}

\input{tab/depth}

\subsection{Evaluation}

\noindent
\textbf{Large-Scale Metric Mapping.} We benchmark our system on KITTI~(\cref{tab:kitti_pose}), LaMAria~(\cref{tab:lamaria_pose}), and Oxford Day and Night~(\cref{tab:oxford_pose}), with qualitative results in \cref{fig:topdown}. On KITTI, we achieve state-of-the-art tracking results without loop closure, outperforming AMB3R-SLAM~\cite{wang2026amb3rslam} by 70\% with loop closure. On LaMAria, our method maintains robust mapping over long horizons while baselines drift over time.  On Oxford Day \& Night, our method maintains consistent accuracy across day and night, showing that 2D street maps provide a structural prior against visual degradation. Notably, unlike conventional visual SLAM, our pipeline tracks directly in absolute geographic coordinates. In \cref{tab:acomega}, we evaluate the geo-referencing of our estimated trajectories: our mapping pipeline enables accurate global localization, with our unified model achieving superior performance over a modular baseline combining AutoCompass~\cite{tirado2026autocompass} and VGGT-$\Omega$~\cite{wang2026vggtomega}, highlighting both the benefit of a unified architecture and the versatility of our mapping framework across diverse city-scale mapping.

\noindent
\textbf{Versatile Modalities.} As shown in \cref{tab:kitti_pose,tab:lamaria_pose}, our method can take additional sensors: stereo cameras prevent scale drift in ambiguous scenes (e.g., KITTI-01), IMU gravity mitigates vertical drift, and GPS enhances robustness.

\noindent
\textbf{Metric Depth Estimation.} In \cref{tab:metric_depth}, we benchmark metric geometry estimation on KITTI against state-of-the-art 3D reconstruction models. 
Our feed-forward model (\textit{Ours (FF)}) consistently outperforms existing baselines, achieving over $2\times$ higher precision on the fine-grained threshold ($\delta_{1.03}$) compared to other methods. 
After pose graph optimization with map localization (\textit{Ours}), the metric accuracy is further improved. 
This highlights that 2D road maps can serve as an effective metric prior for our mapping pipeline.

\input{tab/georeference}

\noindent
\textbf{Map Localization.} In \cref{fig:loc_recall}, we evaluate 3-DoF map localization against the state-of-the-art neural map matcher AutoCompass~\cite{tirado2026autocompass} across three settings: \textit{i) per-frame} probability readout, \textit{ii) sequential fusion} with predicted metric relative poses (the practical setting for our system), and \textit{iii) sequential fusion} with ground-truth relative poses. Overall, our method achieves the best recall across all settings.

In sequential fusion, the neural map matcher~\cite{tirado2026autocompass} localizes each frame independently, thereby benefiting from the variance reduction of multi-frame fusion with independent relative pose estimation. In contrast, our multi-view model jointly attends to all frames for both pose estimation and map localization, its map localization errors are not only temporally correlated, but also coupled with its own relative pose predictions. Consequently, sequential fusion without a matching head yields limited gains in fine-grained accuracy (Ours w/o matching head). Our matching head breaks this correlation on top of the multi-view model, bringing the best of both paradigms with negligible overhead.

\input{fig/recall}

\subsection{Analysis}

\noindent
\textbf{Runtime Analysis.} On a single H100, our monocular system runs at 10--14 FPS with a peak GPU memory of 18 GB.

\noindent
\textbf{Mapping without Horizontal Drift Accumulation.} A fundamental limitation of visual SLAM is its reliance on loop closures to avoid drift. By grounding tracking onto 2D street maps, our system naturally eliminates horizontal drift without loop revisiting. In~\cref{fig:drift}(a), KITTI tracking error decomposition shows that adding loop closures barely affects horizontal error, while vertical error is halved. Moreover, while existing SLAM accumulates drift over time, our 2D error remains stable throughout the sequence (\cref{fig:drift}(b)).

\noindent
\textbf{Ablation Studies on Training.} In \cref{tab:ab_train}, we evaluate the impact of our pseudo ground-truth generation pipeline against training on raw GPS-registered SfM poses from Mapillary~\cite{mapillary}. Because consumer-grade GPS suffers from severe multipath errors and systematic offsets in urban environments, supervising the model on these raw labels injects these biases into our model, reducing single-frame R@1\,m from $38.4\%$ to $30.1\%$. Notably, this performance gap widens under multi-frame sequential fusion  ($+10.0\%$ with predicted poses and $+12.9\%$ with ground-truth poses). This is because while multi-frame fusion averages out zero-mean noise, it cannot correct the systematic biases.

\input{fig/drift}

\input{tab/ablation_pgt}

\input{tab/ablation_mapping}

\noindent
\textbf{Ablation Studies on Large-Scale Mapping.} In \cref{tab:ab_map}, we ablate our mapping pipeline designs. Without map localization, our model suffers from accumulated drift. Without the metric-scale head, we need to rely on the peak of the map localization to obtain the metric-scale factor. Due to the ambiguity of the map localization, this results in scale drift and catastrophic tracking failure. Finally, removing max-mixture significantly degrades ATE. This shows that due to the ambiguity of the map localization, we need to keep multiple hypotheses for robust mapping.

\noindent
\textbf{Limitations and Future Work.} Our system may struggle on long stretches of featureless roads, where 2D maps provide limited constraints. However, in such scenarios, GNSS signals are rarely corrupted by urban multipath errors and can be readily integrated. Furthermore, our system still exhibits vertical drift without loop closure. Future work can use digital elevation models to avoid vertical drift.

%% file: fig/topdown_stack.tex
\providecommand{\tdchunkdir}{chunk_views}
\providecommand{\tdnchunk}{4}
\begin{figure*}[t]
    \centering
    \newlength{\tdsw}\newlength{\tdsc}
    \ifnum\tdnchunk=3
        \setlength{\tdsw}{\dimexpr(\textwidth-2.5mm)/4\relax}
        \setlength{\tdsc}{\dimexpr(\tdsw-1mm)/3\relax}
        \def\tdmark{_marked3}
    \else
        \setlength{\tdsw}{\dimexpr(\textwidth-2.375mm)*4/15\relax}
        \setlength{\tdsc}{\dimexpr(\tdsw-1.5mm)/4\relax}
        \def\tdmark{_marked}
    \fi
    \newcommand{\tdunit}[2]{%
        \includegraphics[width=\tdsw]{#1\tdmark.jpg}\hspace{0.5mm}%
        \begin{minipage}[b]{\tdsc}\offinterlineskip
            \includegraphics[width=\tdsc]{fig/\tdchunkdir/#2_0.jpg}\par\vspace{0.5mm}
            \includegraphics[width=\tdsc]{fig/\tdchunkdir/#2_1.jpg}\par\vspace{0.5mm}
            \includegraphics[width=\tdsc]{fig/\tdchunkdir/#2_2.jpg}%
            \ifnum\tdnchunk>3 \par\vspace{0.5mm}\includegraphics[width=\tdsc]{fig/\tdchunkdir/#2_3.jpg}\fi
        \end{minipage}}
    {\offinterlineskip
    \tdunit{fig/kitti_topdown/kitti00_topdown}{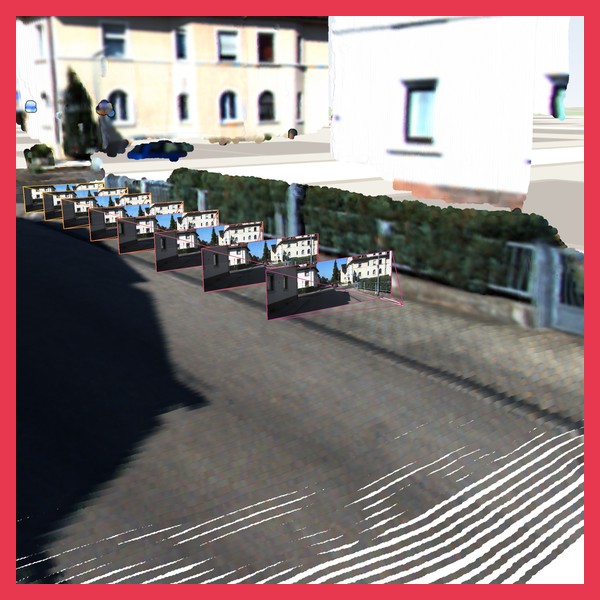}\hspace{1mm}%
    \tdunit{fig/kitti_topdown/kitti02_topdown}{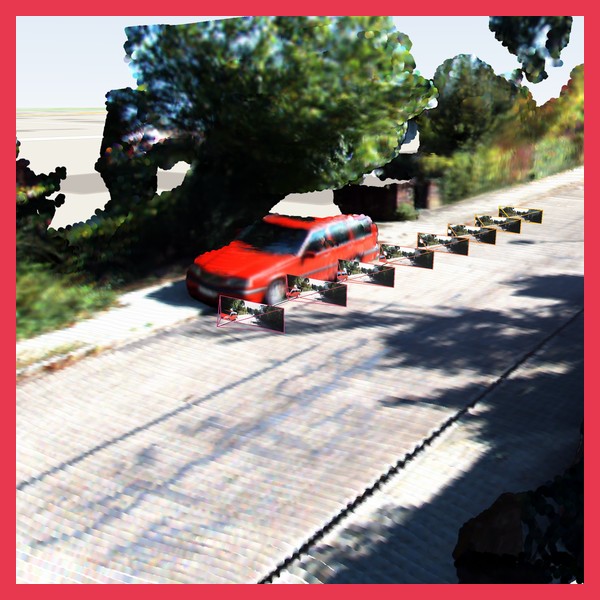}\hspace{1mm}%
    \tdunit{fig/kitti_topdown/kitti08_topdown}{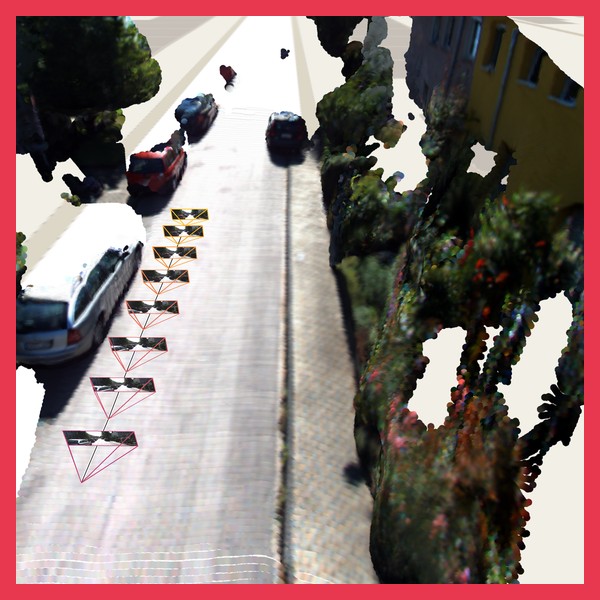}\par\vspace{1mm}
    \tdunit{fig/lamaria_topdown/lamaria_s119_topdown}{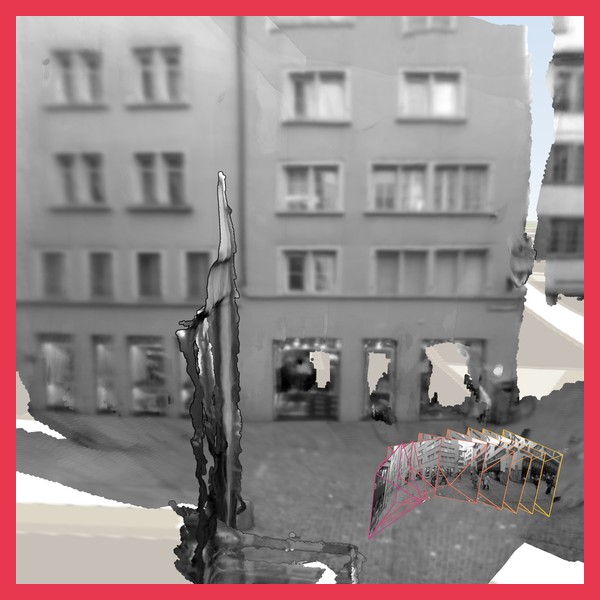}\hspace{1mm}%
    \tdunit{fig/lamaria_topdown/lamaria_s212_topdown}{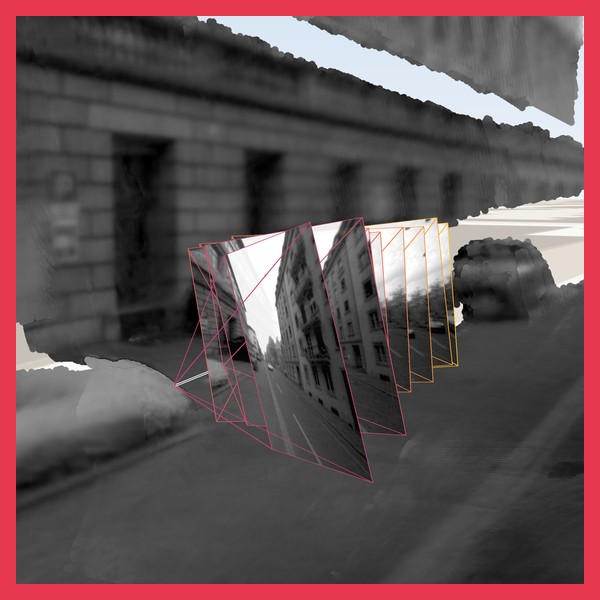}\hspace{1mm}%
    \tdunit{fig/lamaria_topdown/lamaria_s317_topdown}{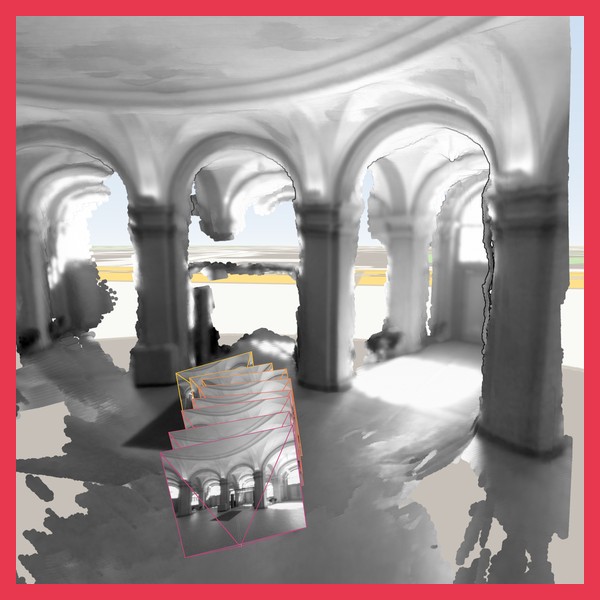}\par}
    \vspace{-1mm}
    \caption{\textbf{Large-Scale Online Mapping on KITTI~\cite{geiger2012kitti} (Top) and LaMAria~\cite{krishnan2025lamaria} (Bottom).} Top-down views of the dense reconstruction of our monocular system without loop closure or alignment to the ground-truth trajectory.}
    \label{fig:topdown}
\end{figure*}

%% file: tab/oxford.tex
\begin{table}[t]
\centering
\setlength{\tabcolsep}{3pt}
\caption{\textbf{Comparison of ATE [m]$\downarrow$ on Oxford Day and Night.} We report $\mathrm{Sim}(3)$/$\mathrm{SE}(3)$-aligned ATE.}
\vspace{-2mm}
\label{tab:oxford_pose}
\resizebox{\columnwidth}{!}{
\begin{tabular}{clr@{/}lr@{/}lr@{/}lr@{/}lr@{/}l}
\toprule
& \textbf{Method} & \multicolumn{2}{c}{Bod} & \multicolumn{2}{c}{HBA} & \multicolumn{2}{c}{Keb} & \multicolumn{2}{c}{Obs} & \multicolumn{2}{c}{Avg.} \\
\midrule
\multirow{5}{*}{\rotatebox[origin=c]{90}{\small\textbf{Day}}}
& & \multicolumn{2}{c}{\small 23/7.1km} & \multicolumn{2}{c}{\small 6/0.9km} & \multicolumn{2}{c}{\small 13/3.5km} & \multicolumn{2}{c}{\small 13/2.8km} & \multicolumn{2}{c}{\small 55/14.3km} \\
& LingBot-Map~\cite{chen2026lingbotmap} & 12.44 & - & 2.19 & - & 4.38 & - & 4.20 & - & 7.47 & - \\
& AMB3R-SLAM~\cite{wang2026amb3rslam} & 2.51 & - & 1.82 & - & 1.45 & - & 1.31 & - & 1.90 & - \\
& VidMap~\cite{pataki2026vidmap} & 2.48 & - & \textbf{0.59} & - & \textbf{0.79} & - & 0.64 & - & 1.44 & - \\
& \textbf{Ours} & \textbf{0.86} & \textbf{0.98} & 1.10 & \textbf{1.46} & 1.12 & \textbf{1.21} & \textbf{0.60} & \textbf{0.75} & \textbf{0.89} & \textbf{1.03} \\
\midrule
\multirow{5}{*}{\rotatebox[origin=c]{90}{\small\textbf{Night}}}
& & \multicolumn{2}{c}{\small 21/5.5km} & \multicolumn{2}{c}{\small 4/0.7km} & \multicolumn{2}{c}{\small 11/3.3km} & \multicolumn{2}{c}{\small 12/3.0km} & \multicolumn{2}{c}{\small 48/12.6km} \\
& LingBot-Map~\cite{chen2026lingbotmap} & 14.05 & - & 4.46 & - & 16.93 & - & 7.53 & - & 12.28 & - \\
& AMB3R-SLAM~\cite{wang2026amb3rslam} & 2.68 & - & 1.39 & - & 3.40 & - & 3.24 & - & 2.88 & - \\
& VidMap~\cite{pataki2026vidmap} & 3.34 & - & \textbf{0.66} & - & 6.73 & - & 2.11 & - & 3.59 & - \\
& \textbf{Ours} & \textbf{1.12} & \textbf{1.44} & 1.04 & \textbf{1.48} & \textbf{1.48} & \textbf{2.05} & \textbf{0.91} & \textbf{1.00} & \textbf{1.14} & \textbf{1.47} \\
\bottomrule
\end{tabular}
}
\vspace{-1mm}
\end{table}

%% file: tab/depth.tex
\begin{table}[t]
\centering
\setlength{\tabcolsep}{2pt}
\caption{\textbf{Metric Depth Evaluation} on KITTI~\cite{geiger2012kitti}. $^\dagger$: train a metric scale head for fair comparison.}
\vspace{-2mm}
\label{tab:metric_depth}
\resizebox{\linewidth}{!}{%
\begin{tabular}{lcccccccc}
\toprule
 & \multicolumn{4}{c}{Point} & \multicolumn{4}{c}{Depth} \\
\cmidrule(lr){2-5} \cmidrule(lr){6-9}
\textbf{Method} & Rel$\downarrow$ & $\delta_{1.03}\uparrow$ & $\delta_{1.10}\uparrow$ & $\delta_{1.25}\uparrow$ & AbsRel$\downarrow$ & $\delta_{1.03}\uparrow$ & $\delta_{1.10}\uparrow$ & $\delta_{1.25}\uparrow$ \\
\midrule
DA3~\cite{lin2025depthanything3} & 16.44 & 2.1 & 26.0 & 78.2 & 28.65 & 0.5 & 2.3 & 19.9 \\
WildMoGe~\cite{xiangli2026wildmoge} & 14.27 & 4.0 & 37.0 & 83.4 & 23.09 & 1.7 & 7.6 & 41.2 \\
AMB3R~\cite{wang2026amb3r} & 12.83 & 8.3 & 51.7 & 90.5 & 14.34 & 13.8 & 43.8 & 85.5 \\
VGGT-$\Omega$~\cite{wang2026vggtomega}$^\dagger$ & 11.07 & 11.1 & 61.4 & 91.2 & 12.77 & 16.1 & 49.4 & 87.3 \\

Ours (FF) & 7.97 & 36.7 & 80.5 & 92.6 & 10.84 & 21.2 & 59.9 & 90.1 \\
Ours & \textbf{7.35} & \textbf{45.1} & \textbf{82.9} & \textbf{92.8} & \textbf{8.21} & \textbf{36.6} & \textbf{77.7} & \textbf{92.3} \\

\bottomrule
\end{tabular}%
}
\vspace{-1mm}
\end{table}

%% file: tab/georeference.tex
\begin{table}[t]
\centering
\setlength{\tabcolsep}{3pt}
\caption{\textbf{Evaluation of Geo-Referencing.} We report 2D ATE [m], position [m], and yaw [$^\circ$] recall without alignment.}
\vspace{-2mm}
\label{tab:acomega}
\resizebox{\columnwidth}{!}{%
\begin{tabular}{llccccccc}
\toprule
 & & ATE 2D [m]$\downarrow$ & \multicolumn{3}{c}{Position [m]} & \multicolumn{3}{c}{Yaw [$^\circ$]} \\
\cmidrule(lr){4-6} \cmidrule(lr){7-9}
 & \textbf{Method} & (Unaligned) & \multicolumn{3}{c}{R@1/3/5$\uparrow$} & \multicolumn{3}{c}{R@1/3/5$\uparrow$} \\
\midrule
\multirow{2}{*}{KITTI} & AC~\cite{tirado2026autocompass}+$\Omega^\dagger$~\cite{wang2026vggtomega}  & 184.80 & 18.9 & 63.0 & 71.1 & 54.6 & 75.7 & 78.6 \\
 & Ours & \textbf{10.75} & \textbf{33.4} & \textbf{84.8} & \textbf{92.2} & \textbf{83.6} & \textbf{98.3} & \textbf{98.5} \\
\midrule
\multirow{2}{*}{LaMAria} & AC~\cite{tirado2026autocompass}+$\Omega^\dagger$~\cite{wang2026vggtomega}  & 2.16 & 59.5 & 93.3 & 96.3 & 23.3 & 57.4 & 75.9 \\
 & Ours & \textbf{1.63} & \textbf{65.1} & \textbf{93.8} & \textbf{97.4} & \textbf{25.4} & \textbf{59.9} & \textbf{77.9} \\
\bottomrule
\end{tabular}%
}
\vspace{-1mm}
\end{table}

%% file: fig/recall.tex
\begin{figure*}[t]
    \centering
    \includegraphics[width=\textwidth]{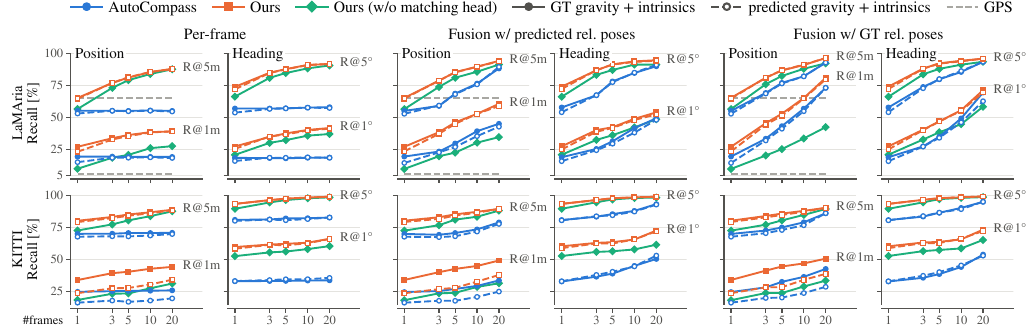}
    \vspace{-6mm}
    \caption{\textbf{Map Localization.} We compare our map localization results against AutoCompass~\cite{tirado2026autocompass} on the LaMAria and KITTI datasets.}
    \label{fig:loc_recall}
\end{figure*}

%% file: fig/drift.tex
\begin{figure}[t]
    \centering
    \includegraphics[width=\columnwidth]{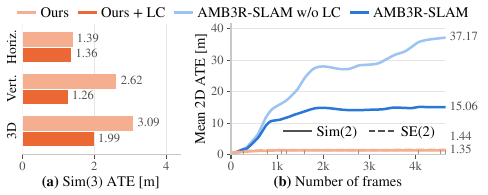}
    \vspace{-6mm}
    \caption{\textbf{Drift on KITTI~\cite{geiger2012kitti}.} (a) ATE decomposition. (b) ATE w.r.t. the frame number. KITTI01 (Highway) is excluded.}
    \label{fig:drift}
\end{figure}

%% file: tab/ablation_pgt.tex
\begin{table}[t]
\centering
\setlength{\tabcolsep}{5pt}
\caption{\textbf{Ablation Study on Training.} Map localization recall [\%]$\uparrow$ on LaMAria with 10 frames.}
\vspace{-2mm}
\resizebox{\columnwidth}{!}{
\begin{tabular}{l cc cc cc}
\toprule
& \multicolumn{2}{c}{Per-frame} & \multicolumn{2}{c}{\makecell{Fusion w/\\pred. poses}} & \multicolumn{2}{c}{\makecell{Fusion w/\\GT poses}} \\
\cmidrule(lr){2-3} \cmidrule(lr){4-5} \cmidrule(lr){6-7}
\textbf{Training labels} & R@1m & R@1$^\circ$ & R@1m & R@1$^\circ$ & R@1m & R@1$^\circ$ \\
\midrule
Raw GT & 30.1 & 37.0 & 42.7 & 44.5 & 52.1 & 48.2 \\
Ours & \textbf{38.4} & \textbf{40.2} & \textbf{52.7} & \textbf{48.8} & \textbf{65.0} & \textbf{55.6} \\
\bottomrule
\end{tabular}
}
\vspace{-1mm}
\label{tab:ab_train}
\end{table}

%% file: tab/ablation_mapping.tex
\begin{table}[t]
\centering
\setlength{\tabcolsep}{2.5pt}
\caption{\textbf{Ablation Study on Mapping.} Window-AUC [\%]$\uparrow$ and mean ATE [m]$\downarrow$ on LaMAria, as in \cref{tab:lamaria_pose}.}
\vspace{-2mm}
\label{tab:ab_map}
\resizebox{\columnwidth}{!}{
\begin{tabular}{l@{\hskip 6pt}ccccc@{\hskip 6pt}cc}
\toprule
& \multicolumn{5}{c}{\textbf{Window-AUC} [\%]$\uparrow$} & \multicolumn{2}{c}{\textbf{ATE} [m]$\downarrow$} \\
\cmidrule(lr){2-6}\cmidrule(lr){7-8}
\textbf{Method} & 100\,m & 200\,m & 500\,m & 1\,km & Full & $\mathrm{Sim}(3)$ & $\mathrm{SE}(3)$ \\
\midrule
Ours w/o $E_{\mathrm{map}}$ & 85.8 & 83.8 & 78.5 & 73.2 & 70.1 & 22.19 & 37.57 \\
Ours w/o scale head & 47.5 & 39.7 & 38.3 & 37.8 & 33.8 & 80.04 & 146.35 \\
Ours w/o null & 85.6 & 88.0 & 92.6 & 95.3 & 96.5 & 2.77 & 2.81 \\
Ours w/o top-5 & 87.7 & 90.5 & \textbf{94.8} & \textbf{96.6} & 96.6 & 2.53 & 2.54 \\
Ours w/o max-mixture & 79.4 & 77.9 & 81.3 & 83.8 & 83.6 & 19.51 & 20.48 \\
Ours & \textbf{88.1} & \textbf{91.1} & \textbf{94.8} & 96.5 & \textbf{97.2} & \textbf{2.07} & \textbf{2.08} \\
\bottomrule
\end{tabular}
}
\vspace{-1mm}
\end{table}

%% file: sec/5_con.tex
\section{Conclusion}
We have presented \papername{}, a framework that grounds monocular visual odometry and dense 3D reconstruction onto 2D street maps. Our system consists of a multi-view transformer that unifies map localization and 3D reconstruction, a pseudo ground-truth generation pipeline to train our model at scale, and a pipeline that achieves kilometer-scale metric mapping. By leveraging 2D street maps as a structural prior, \papername{} avoids horizontal drift and achieves large-scale, gravity-aligned, geo-referenced, metric-scale online localization and mapping with state-of-the-art quality.

%% file: sec/X_suppl.tex
\clearpage
\maketitlesupplementary
\appendix
\setcounter{dbltopnumber}{2}

\section{Additional Model Details}

\subsection{Neural Map Matching Head}
\label{sec:supp_matching}

Following OrienterNet~\cite{sarlin2023orienternet} and AutoCompass~\cite{tirado2026autocompass}, our neural map matching head performs independent per-frame matching against 2D map tiles to achieve sub-meter precision. Specifically, we extract features from our frozen geometry encoder and upsample them with a DPT head. We leverage predicted gravity and intrinsics to rectify the upsampled feature map and project it onto the BEV grid using depth bin probabilities predicted by an MLP head on top of depth DPT features. A lightweight map encoder extracts features from the map tile $M_j$, and the BEV features are exhaustively correlated against neural map features across 2D translations and rotations, yielding the fine-grained localization volume $\mathbf{V}^{\mathrm{h}}_j(\mathbf{x}, r)$. At inference, we fuse the multi-view volume $\mathbf{V}_j$ with the matching head volume $\mathbf{V}^{\mathrm{h}}_j$ to obtain the sharpened posterior $\mathbf{V}'_j$, which inherits the robustness of the multi-view model and the fine-grained precision from the matching head. This also alleviates the temporal bias in the multi-view model, improving localization performance under multi-frame sequential fusion.

\subsection{Metric-scale Head}
\label{sec:supp_scale_head}

The metric-scale head predicts the log metric scale $s_j$ to convert scale-invariant geometry into metric scale. It takes multi-scale features from the geometry decoder and combines them with the predicted focal length (with gradients detached). At inference, the scale measurement $\hat{s}_i$ of submap $i$ in \cref{eq:vmo_op_scale} is obtained by averaging $s_j$ across its submap frames.

\subsection{Gravity Head}
\label{sec:supp_gravity_head}

The gravity head predicts the unit gravity vector $\hat{\mathbf{g}}_j^{\fC_j}$ in each camera frame, similarly taking the multi-scale geometric features conditioned on the predicted focal length as input. We map the per-frame gravity estimates to the sequence coordinate frame $\fS$ and average them to form the sequence gravity $\bar{\mathbf{g}}^\fS$, which levels each submap at inference.

\section{Additional Training Details}

\subsection{Training Losses}
\label{sec:supp_losses}

\noindent
\textbf{Camera Loss.} Following VGGT-$\Omega$~\cite{wang2026vggtomega}, we optimize the camera parameters consisting of the translation $\mathbf{t}_j$, rotation $\mathbf{R}_j$, and field of view $\boldsymbol{\phi}_j$ of each frame:
\begin{equation}
\begin{aligned}
    \gL_{\mathrm{cam}} = \lambda_{\mathrm{cam}} \Big[ & \frac{1}{N} \sum_j \Big( \|\hat{\mathbf{t}}_j - \mathbf{t}_j\|_1 + \angle\big(\hat{\mathbf{R}}_j^\top \mathbf{R}_j\big) \\
    & + \lambda_{\mathrm{fov}}\, \|\hat{\boldsymbol{\phi}}_j - \boldsymbol{\phi}_j\|_1 \Big) + \gL_{\mathrm{pair}} \Big],
\end{aligned}
\end{equation}
\noindent
where $\lambda_{\mathrm{cam}} = 5$ and $\lambda_{\mathrm{fov}} = 0.5$. $\gL_{\mathrm{pair}}$ is a pairwise pose loss over all frame pairs $\mathcal{P}$, with relative poses $(\mathbf{R}_{jk}, \mathbf{t}_{jk})$:
\begin{equation}
\begin{aligned}
    \gL_{\mathrm{pair}} = {} & \frac{1}{|\mathcal{P}|} \sum_{j,k \in \mathcal{P}} \Big( \tfrac{1}{\sqrt{2}} \|\hat{\mathbf{R}}_{jk} - \mathbf{R}_{jk}\|_F + \|\hat{\mathbf{t}}_{jk} - \mathbf{t}_{jk}\|_1 \\
    & + 2 \log\big(1 + \|\hat{\mathbf{a}}_{jk}\|_2 \|\mathbf{a}_{jk}\|_2 - \hat{\mathbf{a}}_{jk}^\top \mathbf{a}_{jk}\big) \Big),
\end{aligned}
\end{equation}
\noindent
where $\mathbf{a}_{jk} = (\mathbf{t}_{jk}^\top, 1)^\top$ is homogeneous relative translation.

\noindent
\textbf{Scale Alignment.} Before the camera, depth and point losses, we solve for the scale $\alpha$ that aligns the predicted depths of a sample with the ground truth, using the robust weighted-$\ell_1$ solver of MoGe~\cite{wang2025moge}, and multiply the predicted depths and camera translations by $\alpha$.

\noindent
\textbf{Depth Loss.} We use the confidence-aware depth loss of VGGT-$\Omega$~\cite{wang2026vggtomega} without its gradient term:
\begin{equation}
    \gL_{\mathrm{depth}} = \frac{1}{|\Omega|} \sum_{j,i} \Big( c_{ji}\, w_{ji} |\hat{d}_{ji} - d_{ji}| - \lambda_{\mathrm{conf}} \log c_{ji} \Big),
\end{equation}

\noindent
where $c_{ji}$ is the depth confidence, $\lambda_{\mathrm{conf}} = 0.2$, and $\Omega$ denotes the set of valid pixels. $w_{ji}$ inversely reweights pixels by depth to prioritize near-range geometry. Top 2\% residuals are discarded to improve the robustness of the training.

\noindent
\textbf{Point Loss.} As in VGGT-$\Omega$, we unproject the predicted depth with the predicted camera and the ground-truth depth with the ground-truth camera, both with the ground-truth intrinsics, into points $\hat{\mathbf{P}}_{ji}$ and $\mathbf{P}_{ji}$ in $\fS$ and optimize:
\begin{equation}
    \gL_{\mathrm{point}} = \frac{1}{|\Omega|} \sum_{j,i} w_{ji}\, \|\hat{\mathbf{P}}_{ji} - \mathbf{P}_{ji}\|_1.
\end{equation}

\noindent
\textbf{Gravity Loss.} The gravity head predicts the unit gravity vector $\hat{\mathbf{g}}_j^{\fC_j}$ for each frame in its local camera frame $\fC_j$, which is mapped to the sequence coordinate frame $\fS$ as $\hat{\mathbf{g}}_j^\fS$ via the predicted camera rotation $\hat{\mathbf{R}}_j$. We supervise local gravity using the chordal distance $\|\hat{\mathbf{g}}_j^{\fC_j} - \mathbf{g}_j^{\fC_j}\|_2 = 2 \sin(\theta_j / 2)$ for an angular error $\theta_j$:
\begin{equation}
    \gL_{\mathrm{grav}} = \frac{1}{N} \sum_j \Big( \|\hat{\mathbf{g}}_j^{\fC_j} - \mathbf{g}_j^{\fC_j}\|_2 + \lambda_{\mathrm{cons}}\, \|\hat{\mathbf{g}}_j^\fS - \bar{\mathbf{g}}^\fS\|_2 \Big),
\end{equation}
\noindent
where we set $\lambda_{\mathrm{cons}} = 0.1$. Unlike the cosine distance, the chordal distance avoids vanishing gradients as angular errors approach zero.

\noindent
\textbf{Metric Scale Loss.} We supervise the predicted log metric scale $s_j$ via an $\ell_1$ loss against the ground-truth log scale $s^*$:
\begin{equation}
    \gL_{\mathrm{scale}} = \frac{1}{N} \sum_j \big| s_j - s^* \big|,
\end{equation}

\noindent
\textbf{Map Localization Loss.} Following the region-mass formulation of AutoCompass~\cite{tirado2026autocompass}, $\gL_{\mathrm{loc}}$ minimizes the negative log posterior probability mass of \cref{eq:joint_v2} within a $3 \times 3$-pixel spatial window $\mathcal{W}_j$, with a Gaussian-smoothed heading target $k_j(r)$, to account for noise in our pseudo ground truth:
\begin{equation}
    \gL_{\mathrm{loc}} = -\frac{1}{N} \sum_j \log \sum_{\mathbf{x} \in \mathcal{W}_j} \exp\!\Big(\sum_r k_j(r) \log \mathbf{V}_j(\mathbf{x}, r)\Big).
\end{equation}

\noindent
\textbf{Neural Map Matching Head.} We train the matching head in a second stage with $g_\theta$ frozen, using $\gL_{\mathrm{loc}}$ on its own volume as the only loss.

\subsection{Map Tile Sampling}
\label{sec:supp_tile}

As shown in the toy example in \cref{fig:supp_leakage}, sampling independent tile offsets across frames leaks ground-truth information: with accurate relative poses across frames, independent tile offsets allow the model to trivially derive the ground-truth location directly from the perturbed map tile, bypassing the need to learn map localization from visual observations. Thus, we use tile sampling with temporally correlated noise. Specifically, each $128 \times 128$\,m map tile (at 2 pixels/m) is shifted from the ground truth by a uniform base offset shared across all frames plus an Ornstein--Uhlenbeck walk:
\begin{equation}
    \mathbf{w}_j = \rho\, \mathbf{w}_{j-1} + \sigma \sqrt{1 - \rho^2}\, \boldsymbol{\epsilon}_j, \qquad \rho = e^{-\Delta t / \tau},
\end{equation}
\noindent
where $\boldsymbol{\epsilon}_j \sim \mathcal{N}(\mathbf{0}, \mathbf{I})$, $\mathbf{w}_0 \sim \mathcal{N}(\mathbf{0}, \sigma^2 \mathbf{I})$, $\Delta t$ is the frame time step, $\tau$ is the temporal correlation constant, and $\sigma$ controls the noise scale.

\input{fig/leakage}

\subsection{Training Data}

\noindent
\textbf{Data Simulation.} We use six towns in CARLA~0.9.15~\cite{do2017carla} (Town01--05 and Town10HD) to render synthetic sequences that consist of 3,000 scenes and 150k frames. The dataset models both vehicle and pedestrian trajectories under diverse weather conditions, dynamic traffic, and varying camera setups. Ground-truth 2D map rasters are procedurally synthesized from CARLA's OpenDRIVE road graphs and semantic labels of the 3D assets. In this way, we can obtain synthetic data with perfect geo-referencing and dense metric depth ground truth for training our model.

\noindent
\textbf{Data Filtering.} We train our model on a mixture of crowd-sourced Mapillary sequences (MPSD~\cite{antequera2020mpsd}, MGL~\cite{sarlin2023orienternet}),  survey-grade Mapillary Metropolis~\cite{mapillary}, and our CARLA simulation~\cite{do2017carla}. For MPSD and MGL, we create pseudo ground-truth via AutoCompass~\cite{tirado2026autocompass} and filter candidate scenes across three criteria: (i) \emph{geo-referencing validity}, discarding scenes where the median SfM-to-GPS distance exceeds 5\,m; (ii) \emph{depth completeness}, requiring at least 5\% and 20\% valid depth coverage for MPSD and MGL respectively, and (iii) \emph{pose--depth consistency}, filtering out the scenes with poor multi-view covisibility with baselines $\ge 1$\,m. Furthermore, to ensure reliable map supervision, we reject scenes where pseudo-ground-truth optimization diverges by more than 15\,m or $20^\circ$ from the SfM trajectory. In total, 42,013 scenes pass this filtering, yielding over 700k frames for training.

\noindent
\textbf{Data Coverage.} MGL~\cite{sarlin2023orienternet} contains 11 cities (Avignon, Berlin, Helsinki, Le Mans, Milan, Montrouge, Nantes, Paris, San Francisco, Toulouse, and Vilnius), Mapillary Metropolis~\cite{mapillary} is in Detroit, and MPSD~\cite{antequera2020mpsd} has global coverage. Our training data does not overlap with any evaluation benchmark: the closest training frame lies 0.7\,km from KITTI, 2.6\,km from LaMAria, and 54.5\,km from Oxford.

\section{Additional Evaluation Details}

\subsection{KITTI 03 Ground Truth}

As KITTI did not release raw GPS data for sequence~03, we supply our own geo-referenced ground truth using a coarse-to-fine registration pipeline. We first align the trajectory with 2D OSM road centerlines for initialization, and then perform fine registration by aligning LiDAR point clouds to public geographic survey data, including a digital terrain model and LoD2 building models, via ICP. We validate this pipeline on three neighboring drives recorded on the same day with OXTS GPS/INS ground truth (drives 0061, 0064, and 0070). Our registration pipeline achieves an average 2D position error of $0.28$\,m and a heading error of $0.07^\circ$. This confirms that our registered trajectory is accurate enough to serve as the ground truth for geo-referencing.

\subsection{Evaluation Metrics}

\noindent
\textbf{Camera Tracking.} We evaluate our trajectory accuracy via the root-mean-square Absolute Trajectory Error (ATE) of 3D camera positions. To evaluate metric-scale camera tracking, we use two different alignment protocols:
\begin{itemize}[leftmargin=*,noitemsep,topsep=0pt]
    \item \emph{$\mathrm{Sim}(3)$-aligned ATE} estimates a 7-DoF similarity transformation (rotation, translation, and a scale factor) to ground truth. While commonly used to evaluate monocular SLAM, it cannot measure metric-scale estimation.
    \item \emph{$\mathrm{SE}(3)$-aligned ATE} estimates only a 6-DoF rigid transformation (scale fixed to $1$), directly measuring metric-scale trajectory accuracy. Notably, our method achieves nearly identical $\mathrm{Sim}(3)$ and $\mathrm{SE}(3)$ ATE across the majority of test scenes, demonstrating accurate metric-scale tracking.
\end{itemize}
On LaMAria (\cref{tab:lamaria_pose}), following VidMap~\cite{pataki2026vidmap}, we additionally report \emph{Window-AUC} over path lengths of $\{100\,\mathrm{m}, 200\,\mathrm{m}, 500\,\mathrm{m}, 1\,\mathrm{km}\}$ and the full trajectory, measuring the area under the cumulative translation-error curve up to $5\%$ of the window length after $\mathrm{Sim}(3)$ alignment.

\noindent
\textbf{Map Localization.} To evaluate geo-referenced localization (\cref{tab:acomega,fig:loc_recall}), we report \emph{unaligned} 2D ATE and position/heading recall (R@1/3/5\,m and R@1/3/5$^\circ$) directly in world coordinates without any trajectory alignment.

\noindent
\textbf{Metric Geometry Estimation.} For metric reconstruction on KITTI (\cref{tab:metric_depth}), we evaluate both unprojected point clouds and depth maps against LiDAR ground truth without scale alignment. We report relative error ($\mathrm{Rel}$) and threshold accuracy $\delta_\tau$ ($\tau \in \{1.03, 1.10, 1.25\}$), where the $\delta_{1.03}$ threshold highlights our metric-scale precision.

\section{Additional Mapping Pipeline Details}
\label{sec:supp_bias}

\noindent
\textbf{Submap-based Pose Graph Optimization.} Our mapping pipeline divides the video into overlapping submaps of $N = 16$ frames with 50\% overlap. Each submap state $\xi_i = (\mathbf{p}_i, \phi_i, s_i)$ is parameterized by its 2D planar position $\mathbf{p}_i \in \mathbb{R}^2$, heading $\phi_i \in [-\pi, \pi)$, and log metric scale $s_i \in \mathbb{R}$. We solve \cref{eq:vmo_op_energy} over a sliding window of 30 submaps using Levenberg--Marquardt optimization with analytic Jacobians. Since the max-mixture formulation contains several discrete mode selections, we solve it via alternating between updating discrete mode selection and re-solving the pose graph optimization until convergence.

\noindent
\textbf{Ego-motion Term.} We estimate the $\mathrm{Sim}(2)$ transformation $\Delta\hat{\xi}_i$ between consecutive submaps from their overlapping frames after gravity leveling. The relative rotation is computed as the circular median of the per-frame relative rotations, and the relative translation and log scale are then solved via linear least squares over the camera centers. The diagonal standard deviations of $\Sigma_i = \mathrm{diag}(\sigma_p^2, \sigma_p^2, \sigma_\phi^2, \sigma_s^2)$ are estimated from the alignment residuals for position, heading, and log scale, respectively.

\noindent
\textbf{Map Term.} We extract the top $M = 5$ modes from $\bar{\mathbf{V}}_i$ via non-maximum suppression and compute each component's mean, covariance $\Sigma_i^m$, and probability mass $\pi_i^m$ as the moments within a $\pm 3\,\mathrm{m} \times \pm 15^\circ$ neighborhood around its peak (with the null weight $\pi_i^0$ set to the mass of the same neighborhood at the median volume probability).

\noindent
\textbf{Initialization.} We initialize the trajectory using the 2D position of the first frame as $\mathbf{p}_{\mathrm{init}}$ with a 2\,m isotropic prior ($\Sigma_{\mathrm{init}} = 4\mathbf{I}$), or a noisy GPS fix with its reported uncertainty. The initial heading is resolved directly from the map localization peaks of the first submap.

\input{tab/supp_gps_start}
\input{tab/supp_gps_start_georef}

\input{tab/supp_lamaria}
\input{fig/supp_degraded}

\noindent
\textbf{Metric Scale Bias.} The metric-scale prediction $\hat{s}_i$ may exhibit a systematic bias $s_b$ across different scenes. To address this, after each pose graph optimization, we remove the scale-head term in \cref{eq:vmo_op_scale} and solve for a reference scale $s_i^{\mathrm{ref}}$ with its variance $\Sigma_i^{\mathrm{ref}}$. Given the residual $r_i = \hat{s}_i - s_i^{\mathrm{ref}}$ and weight $w_i = (\Sigma_s + \Sigma_i^{\mathrm{ref}})^{-1}$, we update the metric-scale bias over the set of frozen submaps $\mathcal{F}$:
\begin{equation}
    s_b = \frac{\sum_{i \in \mathcal{F}} w_i r_i}{\Sigma_b^{-1} + \sum_{i \in \mathcal{F}} w_i},
\end{equation}
where $\Sigma_s = \Sigma_b = 0.1^2$ are the prior variances of the scale measurement and $s_b$, respectively. In this way, we can adaptively estimate the metric-scale bias from visual odometry and map localization.

\noindent
\textbf{Heights.} As our pose graph is planar, we recover heights by placing the leveled submaps at their optimized scale and chaining them over the shared frames. Since small gravity errors cause height drift, we smooth the gravity of the submaps over the window before computing heights.

\noindent
\textbf{Loop Closure.} We use MegaLoc~\cite{berton2025megaloc} and 2D distance to retrieve loop candidates for each submap. For each retrieved candidate, we jointly process the first 8 frames of both submaps in a single forward pass and align each half to its submap via $\mathrm{Sim}(3)$ to obtain a 3D relative position constraint to optimize the trajectory.

\section{Additional Results}
\label{sec:supp_nframes}

\noindent
\textbf{Sensitivity to Initialization Noise.} To evaluate robustness to noisy initial positions, we initialize our system on LaMAria using raw device GPS rather than the ground-truth starting position. To account for the GPS cold start, we use the first GPS fix with a reported accuracy within 32\,m as $\mathbf{p}_{\mathrm{init}}$, setting its reported uncertainty as the standard deviation of $\Sigma_{\mathrm{init}}$. As shown in \cref{tab:supp_gps_start,tab:supp_gps_start_georef}, initializing from noisy device GPS achieves nearly identical tracking and geo-referencing accuracy to ground-truth initialization, confirming our system's robustness to initialization noise.

\noindent
\textbf{Map Tile Centers.} To evaluate whether the map tile centers affect the metric-scale estimation,  we share a single map tile centered on the first frame's position prior across all frames of a submap. As in \cref{tab:supp_tile_first}, the feed-forward metric depth performance on KITTI remains almost identical.

\input{tab/supp_tile_first}

\noindent
\textbf{LaMAria Per-Scene Decomposition.} \cref{tab:supp_lamaria} shows per-scene ATE on the LaMAria dataset. Our method achieves the best robustness and tracking accuracy across all scenes.

\noindent
\textbf{Per-Sequence Geo-Referencing.} \cref{tab:supp_georef_seq} decomposes the geo-referencing results of \cref{tab:acomega} per sequence. Under the same large-scale mapping pipeline, our unified model is much more robust than the combination of VGGT-$\Omega$ and AutoCompass~\cite{tirado2026autocompass}.

\input{tab/supp_georef_seq}

\noindent
\textbf{Visually Degraded Scenes.} \cref{fig:supp_degraded} shows our system on three severely degraded sequences: a nighttime Boreas~\cite{lisus2026boreas} drive where ice partially occludes the lens and scatters headlights into severe glare, and two Oxford Night~\cite{wang2026oxforddayandnight} traverses in near darkness. Despite these adverse conditions, our system maintains stable tracking across kilometer-scale trajectories, highlighting the effectiveness of 2D maps as a structural prior when visual observations degrade.

\clearpage
\makeatletter\global\@colroom\@colht\global\vsize\@colht\makeatother

%% file: fig/leakage.tex
\begin{figure}[t]
    \centering
    \includegraphics[width=\columnwidth]{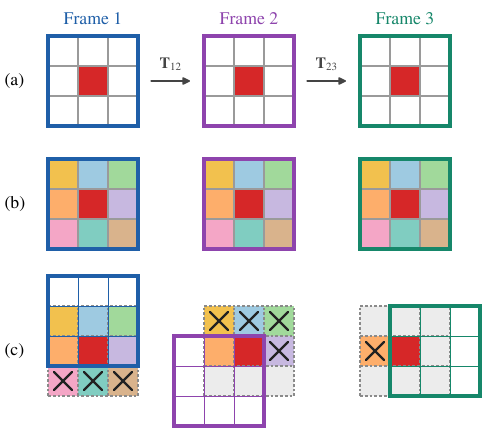}
    \caption{\textbf{Leakage of independent tile offsets.} (a) The map tiles of three frames, centred on the ground truth (red). (b) With the known relative poses, all nine placements of the trajectory (one colour each) fit all three tiles. (c) Each frame's tile is shifted by its own offset, leaving only the ground truth in this example.}
    \label{fig:supp_leakage}
\end{figure}

%% file: tab/supp_gps_start.tex
\begin{table}[t]
\centering
\setlength{\tabcolsep}{3pt}
\caption{\textbf{Starting from device GPS on LaMAria.} Window-AUC [\%]$\uparrow$ and mean ATE [m]$\downarrow$ as in \cref{tab:lamaria_pose}. Both start with the first frame with a GPS reading of reported accuracy within 32\,m.}
\vspace{-2mm}
\label{tab:supp_gps_start}
\resizebox{\columnwidth}{!}{
\begin{tabular}{lccccccc}
\toprule
& \multicolumn{5}{c}{\textbf{Window-AUC} [\%]$\uparrow$} & \multicolumn{2}{c}{\textbf{ATE} [m]$\downarrow$} \\
\cmidrule(lr){2-6}\cmidrule(lr){7-8}
\textbf{Start} & 100\,m & 200\,m & 500\,m & 1\,km & Full & $\mathrm{Sim}(3)$ & $\mathrm{SE}(3)$ \\
\midrule
Ground truth & 87.7 & 90.8 & 94.6 & 96.5 & 97.1 & 1.97 & 1.99 \\
Device GPS & 87.6 & 90.8 & 94.6 & 96.5 & 97.1 & 1.99 & 2.00 \\
\bottomrule
\end{tabular}
}
\vspace{-1mm}
\end{table}

%% file: tab/supp_gps_start_georef.tex
\begin{table}[t]
\centering
\setlength{\tabcolsep}{3pt}
\caption{\textbf{Geo-referencing with a device GPS start on LaMAria.} 2D ATE [m], position [m], and yaw [$^\circ$] recall without alignment.}
\vspace{-2mm}
\label{tab:supp_gps_start_georef}
\resizebox{\columnwidth}{!}{%
\begin{tabular}{lccccccc}
\toprule
 & ATE 2D [m]$\downarrow$ & \multicolumn{3}{c}{Position [m]} & \multicolumn{3}{c}{Yaw [$^\circ$]} \\
\cmidrule(lr){3-5} \cmidrule(lr){6-8}
\textbf{Start} & (Unaligned) & \multicolumn{3}{c}{R@1/3/5$\uparrow$} & \multicolumn{3}{c}{R@1/3/5$\uparrow$} \\
\midrule
Ground truth & 1.63 & 64.2 & 93.7 & 97.4 & 25.4 & 60.1 & 78.1 \\
Device GPS & 1.65 & 64.3 & 93.6 & 97.4 & 25.3 & 60.0 & 78.1 \\
\bottomrule
\end{tabular}%
}
\vspace{-1mm}
\end{table}

%% file: tab/supp_lamaria.tex
\begin{table*}[tp]
\centering
\providecommand{\cmark}{\ding{51}}
\providecommand{\xmark}{\ding{55}}
\setlength{\tabcolsep}{2pt}
\caption{\textbf{Per-sequence ATE [m] ( $\mathrm{Sim}(3)$/$\mathrm{SE}(3)$) on LaMAria} (\cref{tab:lamaria_pose}).}
\vspace{-2mm}
\label{tab:supp_lamaria}
\resizebox{\textwidth}{!}{
\begin{tabular}{lcr@{/}lr@{/}lr@{/}lr@{/}lr@{/}lr@{/}lr@{/}lr@{/}lr@{/}lr@{/}lr@{/}lr@{/}l}
\toprule
\textbf{Method} & \textbf{Metric} & \multicolumn{2}{c}{R-11} & \multicolumn{2}{c}{R-12} & \multicolumn{2}{c}{R-13} & \multicolumn{2}{c}{1-19} & \multicolumn{2}{c}{1-20} & \multicolumn{2}{c}{2-11} & \multicolumn{2}{c}{2-12} & \multicolumn{2}{c}{3-17} & \multicolumn{2}{c}{3-18} & \multicolumn{2}{c}{4-10} & \multicolumn{2}{c}{4-11} & \multicolumn{2}{c}{Avg.} \\
& & \multicolumn{2}{c}{\small 2.4k/0.5km} & \multicolumn{2}{c}{\small 5.1k/1.0km} & \multicolumn{2}{c}{\small 7.0k/1.2km} & \multicolumn{2}{c}{\small 4.6k/1.0km} & \multicolumn{2}{c}{\small 5.1k/1.1km} & \multicolumn{2}{c}{\small 5.9k/1.3km} & \multicolumn{2}{c}{\small 8.4k/2.1km} & \multicolumn{2}{c}{\small 8.9k/2.0km} & \multicolumn{2}{c}{\small 8.5k/1.7km} & \multicolumn{2}{c}{\small 7.1k/1.4km} & \multicolumn{2}{c}{\small 5.6k/1.1km} & \multicolumn{2}{c}{} \\
\midrule
ORB-SLAM3~\cite{campos2021orbslam3} & \xmark & 82.95 & - & 140.61 & - & 73.74 & - & 78.97 & - & 56.43 & - & 83.11 & - & ${>}200$ & - & 114.65 & - & 180.76 & - & 109.57 & - & 135.62 & - & 114.22 & - \\
ORB-SLAM3 + IMU~\cite{campos2021orbslam3} & \cmark & 1.35 & 2.13 & 131.37 & ${>}200$ & 104.10 & 104.10 & 1.65 & 6.41 & 1.93 & 5.05 & 116.84 & 116.84 & 5.07 & 10.64 & 8.83 & 11.31 & ${>}200$ & ${>}200$ & 197.79 & 197.79 & 176.77 & 176.77 & 85.97 & 93.73 \\
VINS-Fusion + IMU~\cite{qin2019vinsfusion} & \cmark & 1.77 & 4.70 & 69.96 & ${>}200$ & 8.26 & 8.82 & 49.37 & ${>}200$ & 75.86 & ${>}200$ & 14.43 & 14.48 & 45.65 & 55.88 & 82.07 & ${>}200$ & 42.19 & 58.32 & 87.97 & ${>}200$ & 36.08 & 36.61 & 46.69 & 107.17 \\
LingBot-Map~\cite{chen2026lingbotmap} & \xmark & 22.10 & - & 108.52 & - & 47.59 & - & 105.71 & - & 63.21 & - & 88.27 & - & 100.06 & - & 98.69 & - & 50.13 & - & 183.40 & - & 140.50 & - & 91.65 & - \\
AMB3R-SLAM~\cite{wang2026amb3rslam} & \xmark & 4.45 & - & 32.23 & - & 38.09 & - & 21.06 & - & 36.69 & - & 39.32 & - & 50.13 & - & 76.88 & - & 57.64 & - & 88.72 & - & 24.79 & - & 42.73 & - \\
VidMap~\cite{pataki2026vidmap} & \xmark & 1.56 & - & 5.74 & - & 51.30 & - & 14.87 & - & 25.87 & - & 43.87 & - & 19.33 & - & 69.61 & - & 48.39 & - & 187.03 & - & 17.84 & - & 44.13 & - \\
\textbf{Ours} & \cmark & 0.95 & 0.96 & 1.14 & 1.15 & 2.55 & 2.55 & 1.11 & 1.14 & 2.31 & 2.41 & 1.23 & 1.23 & 2.29 & 2.30 & 2.55 & 2.55 & 3.46 & 3.47 & 2.36 & 2.36 & 2.80 & 2.80 & 2.07 & 2.08 \\
\midrule
\textbf{Ours + IMU} & \cmark & 0.91 & 0.91 & 1.00 & 1.01 & 2.23 & 2.23 & 1.08 & 1.11 & 2.30 & 2.41 & 1.48 & 1.48 & 2.18 & 2.18 & 2.41 & 2.41 & 1.86 & 1.87 & 2.20 & 2.20 & 1.91 & 1.91 & 1.78 & 1.79 \\
\textbf{Ours + GPS} & \cmark & 1.17 & 1.21 & 1.16 & 1.18 & 1.64 & 1.64 & 1.11 & 1.14 & 2.31 & 2.41 & 1.26 & 1.26 & 2.24 & 2.25 & 1.98 & 1.98 & 3.42 & 3.43 & 1.53 & 1.53 & 2.55 & 2.56 & 1.85 & 1.87 \\
\textbf{Ours stereo} & \cmark & 0.90 & 0.91 & 1.21 & 1.21 & 2.10 & 2.11 & 1.06 & 1.07 & 2.47 & 2.57 & 1.08 & 1.08 & 1.87 & 1.87 & 1.53 & 1.56 & 3.53 & 3.54 & 2.05 & 2.05 & 2.56 & 2.57 & 1.85 & 1.87 \\
\textbf{Ours + GPS + IMU} & \cmark & 1.14 & 1.18 & 1.02 & 1.04 & 1.41 & 1.42 & 1.08 & 1.11 & 2.30 & 2.40 & 1.52 & 1.52 & 2.14 & 2.14 & 1.79 & 1.79 & 1.76 & 1.76 & 1.27 & 1.27 & 1.52 & 1.54 & 1.54 & 1.56 \\
\textbf{Ours stereo + GPS + IMU} & \cmark & 1.00 & 1.00 & 0.99 & 1.01 & 1.32 & 1.33 & 1.01 & 1.01 & 2.47 & 2.58 & 1.43 & 1.43 & 1.79 & 1.79 & 1.33 & 1.35 & 1.74 & 1.74 & 1.10 & 1.10 & 1.50 & 1.53 & 1.43 & 1.44 \\
\bottomrule
\end{tabular}
}
\vspace{-1mm}
\end{table*}

%% file: fig/supp_degraded.tex
\begin{figure*}[t]
    \centering
    \newlength{\degradedmh}\setlength{\degradedmh}{45.9mm}
    \newlength{\degradedih}\setlength{\degradedih}{17.27mm}
    \begin{tabular}[t]{@{}l@{}}
        \includegraphics[height=\degradedmh]{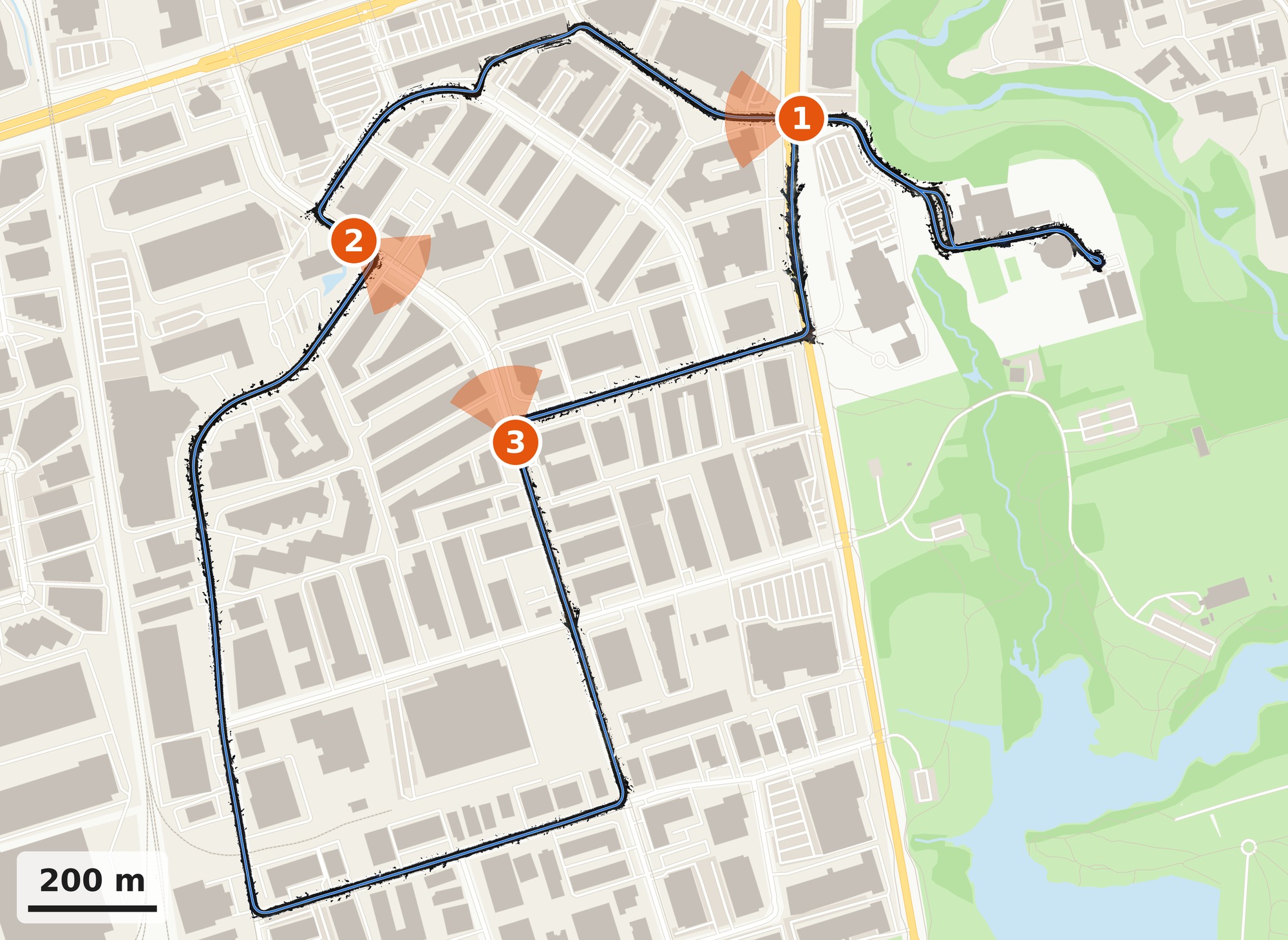}\\[0.5mm]
        \includegraphics[height=\degradedih]{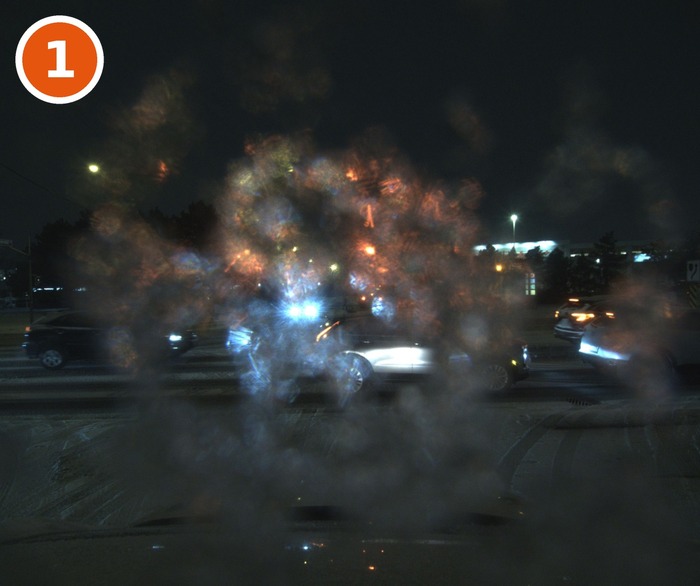}\hspace{0.5mm}%
        \includegraphics[height=\degradedih]{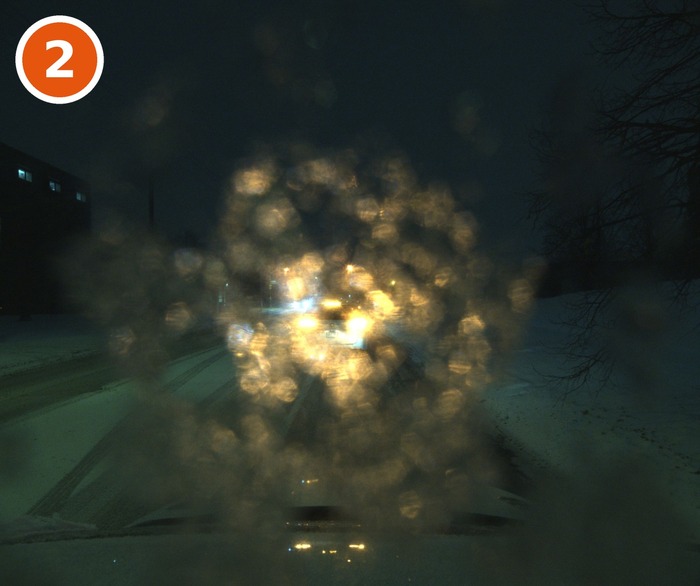}\hspace{0.5mm}%
        \includegraphics[height=\degradedih]{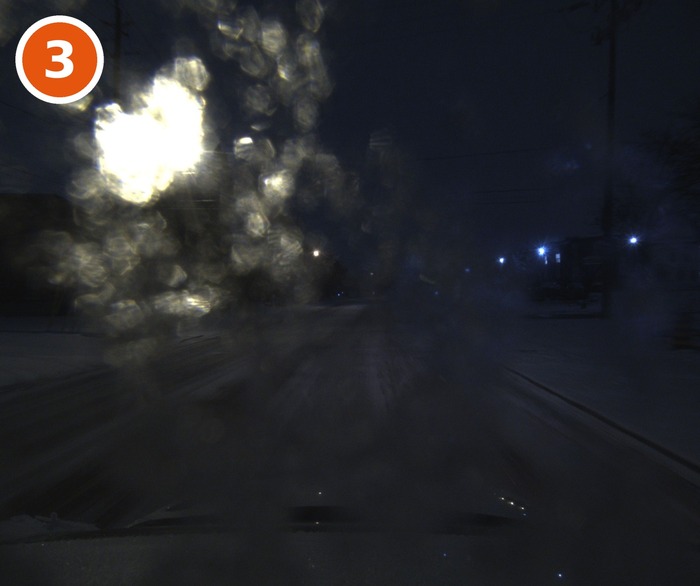}
    \end{tabular}\hspace{3mm}%
    \begin{tabular}[t]{@{}l@{}}
        \includegraphics[height=\degradedmh]{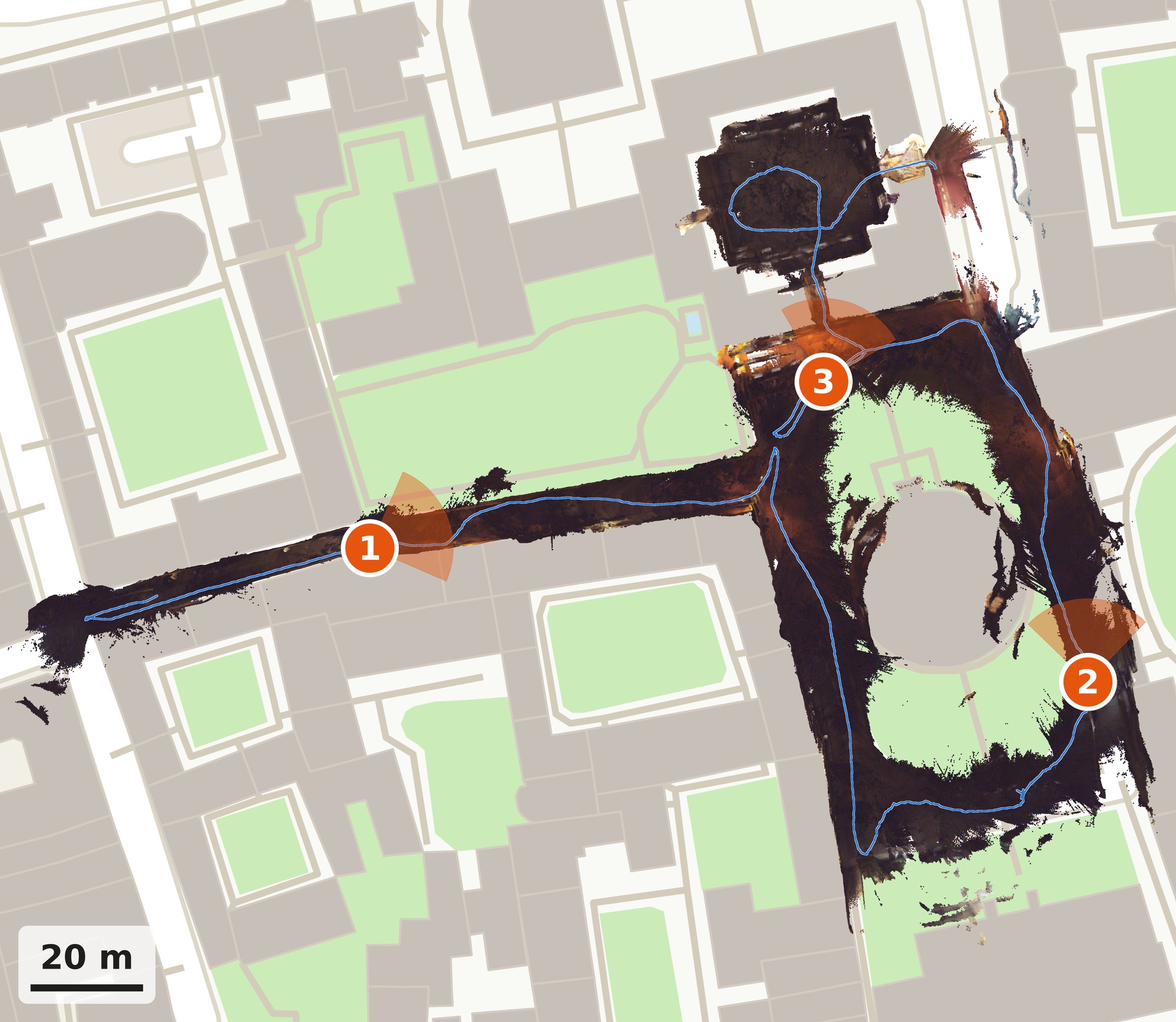}\\[0.5mm]
        \includegraphics[height=\degradedih]{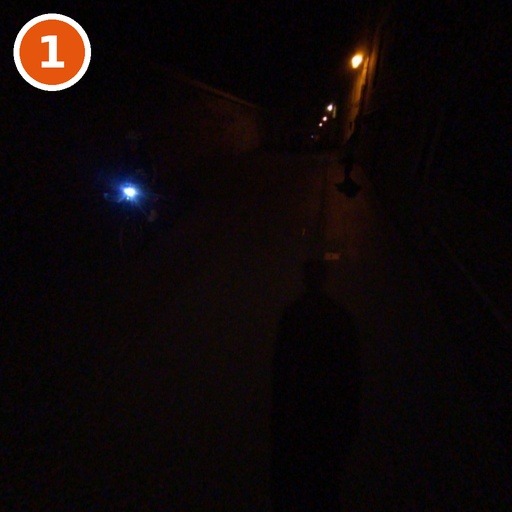}\hspace{0.5mm}%
        \includegraphics[height=\degradedih]{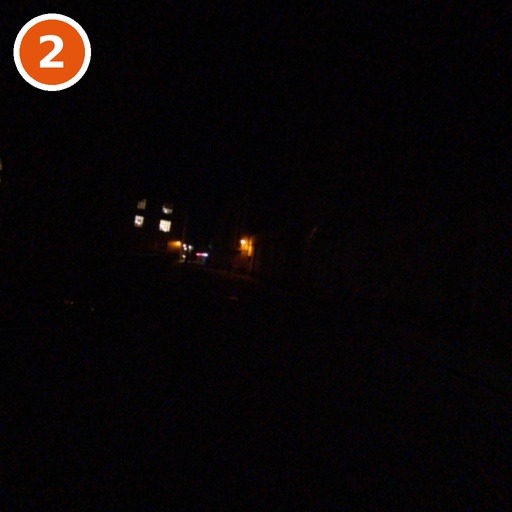}\hspace{0.5mm}%
        \includegraphics[height=\degradedih]{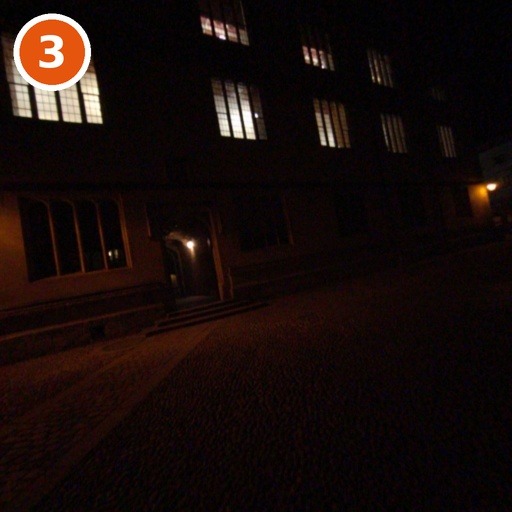}
    \end{tabular}\hspace{3mm}%
    \begin{tabular}[t]{@{}l@{}}
        \includegraphics[height=\degradedmh]{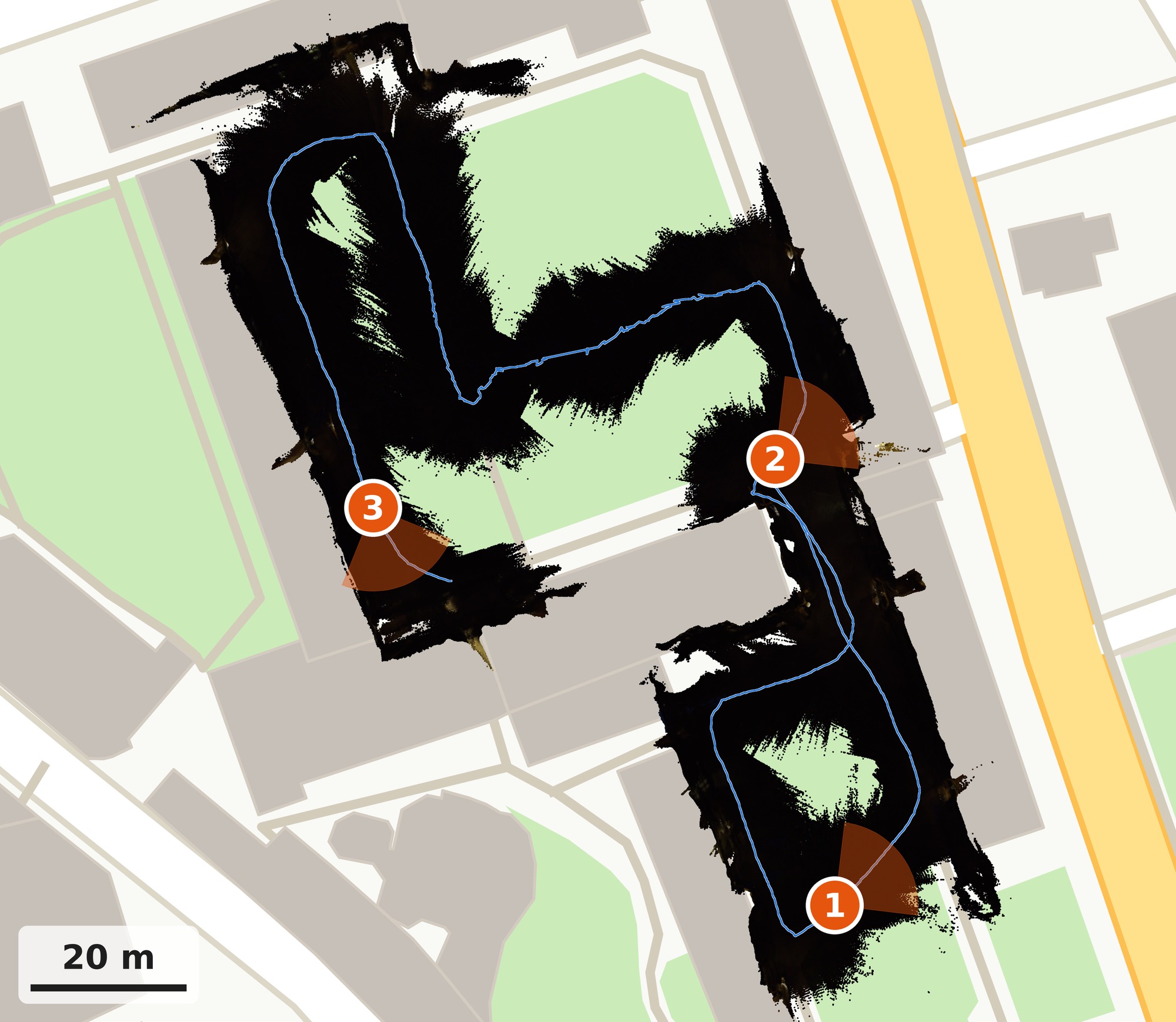}\\[0.5mm]
        \includegraphics[height=\degradedih]{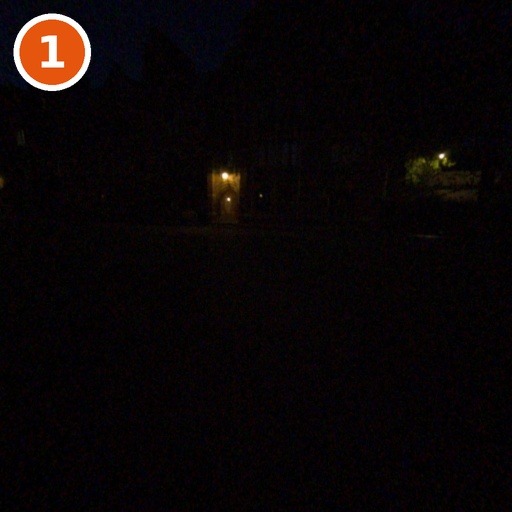}\hspace{0.5mm}%
        \includegraphics[height=\degradedih]{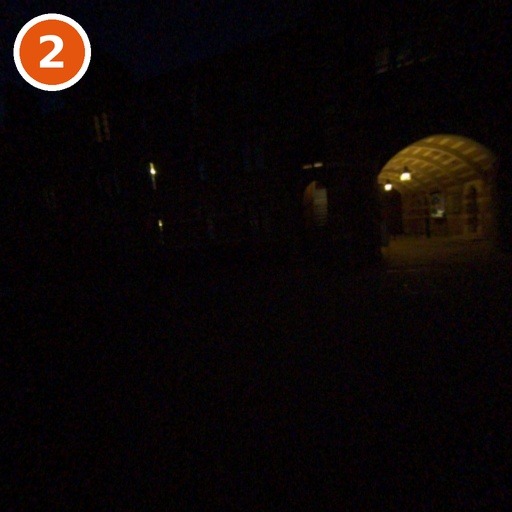}\hspace{0.5mm}%
        \includegraphics[height=\degradedih]{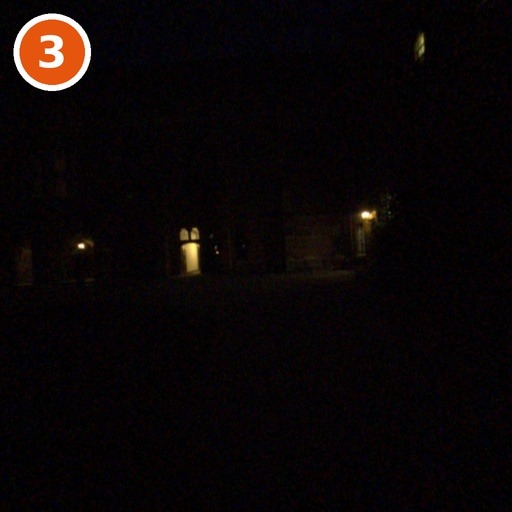}
    \end{tabular}
    \vspace{-3mm}
    \caption{\textbf{Visually Degraded Scenes.} Boreas~\cite{lisus2026boreas} night drive with ice on the lens (5.4\,km), and two Oxford Night~\cite{wang2026oxforddayandnight} scenes.}
    \label{fig:supp_degraded}
\end{figure*}

%% file: tab/supp_tile_first.tex
\begin{table}[t]
\centering
\caption{\textbf{Feed-forward metric depth on KITTI~\cite{geiger2012kitti} with a shared map tile.} Metrics as in \cref{tab:metric_depth}. \emph{First-frame tile}: all frames of a submap share the same map tile.}
\vspace{-2mm}
\label{tab:supp_tile_first}
\resizebox{\columnwidth}{!}{%
\begin{tabular}{lcccc}
\toprule
\textbf{Method} & AbsRel$\downarrow$ & $\delta_{1.03}\uparrow$ & $\delta_{1.10}\uparrow$ & $\delta_{1.25}\uparrow$ \\
\midrule
Ours (FF) & 10.84 & 21.2 & 59.9 & 90.1 \\
Ours (FF), first-frame tile & 10.83 & 21.3 & 60.0 & 90.1 \\
\bottomrule
\end{tabular}%
}
\vspace{-1mm}
\end{table}

%% file: tab/supp_georef_seq.tex
\begin{table*}[t]
\centering
\setlength{\tabcolsep}{4pt}
\caption{\textbf{Per-sequence geo-referencing} on KITTI (left) and LaMAria (right), decomposing \cref{tab:acomega}: AC~\cite{tirado2026autocompass}+$\Omega^\dagger$~\cite{wang2026vggtomega} vs.\ ours, 2D ATE [m] and position [m] / yaw [$^\circ$] recall [\%] without alignment.}
\vspace{-2mm}
\label{tab:supp_georef_seq}
\resizebox{\textwidth}{!}{%
\begin{tabular}{ll ccccccc @{\hspace{24pt}} l ccccccc}
\toprule
 & & \multicolumn{7}{c}{\textbf{KITTI}} & & \multicolumn{7}{c}{\textbf{LaMAria}} \\
\cmidrule(lr){3-9} \cmidrule(lr){11-17}
 & & ATE 2D [m]$\downarrow$ & \multicolumn{3}{c}{Position [m]} & \multicolumn{3}{c}{Yaw [$^\circ$]} & & ATE 2D [m]$\downarrow$ & \multicolumn{3}{c}{Position [m]} & \multicolumn{3}{c}{Yaw [$^\circ$]} \\
\cmidrule(lr){4-6} \cmidrule(lr){7-9} \cmidrule(lr){12-14} \cmidrule(lr){15-17}
\textbf{Method} & \textbf{Seq.} & (Unaligned) & \multicolumn{3}{c}{R@1/3/5$\uparrow$} & \multicolumn{3}{c}{R@1/3/5$\uparrow$} & \textbf{Seq.} & (Unaligned) & \multicolumn{3}{c}{R@1/3/5$\uparrow$} & \multicolumn{3}{c}{R@1/3/5$\uparrow$} \\
\midrule
AC+$\Omega^\dagger$ & \multirow{2}{*}{00} & 1.63 & 39.7 & \textbf{96.1} & \textbf{100.0} & 73.2 & 96.8 & \textbf{99.7} & \multirow{2}{*}{R-11} & 1.11 & 51.6 & \textbf{100.0} & \textbf{100.0} & 20.6 & 53.5 & 72.6 \\
Ours & & \textbf{1.29} & \textbf{60.5} & 95.9 & \textbf{100.0} & \textbf{84.9} & \textbf{99.5} & 99.6 & & \textbf{0.86} & \textbf{74.5} & \textbf{100.0} & \textbf{100.0} & \textbf{25.2} & \textbf{59.3} & \textbf{76.9} \\
\addlinespace[2pt]
AC+$\Omega^\dagger$ & \multirow{2}{*}{01} & 282.51 & \textbf{7.0} & \textbf{19.6} & 21.4 & 28.1 & 48.2 & 68.1 & \multirow{2}{*}{R-12} & \textbf{0.94} & 64.4 & \textbf{100.0} & \textbf{100.0} & 21.6 & \textbf{56.7} & \textbf{77.0} \\
Ours & & \textbf{100.78} & 0.7 & 18.9 & \textbf{23.9} & \textbf{50.8} & \textbf{83.2} & \textbf{83.5} & & \textbf{0.94} & \textbf{79.5} & 99.2 & \textbf{100.0} & \textbf{23.5} & 56.5 & 76.2 \\
\addlinespace[2pt]
AC+$\Omega^\dagger$ & \multirow{2}{*}{02} & 1423.43 & 0.0 & 0.0 & 0.0 & 0.0 & 0.0 & 0.0 & \multirow{2}{*}{R-13} & \textbf{1.80} & 54.0 & \textbf{93.2} & \textbf{95.5} & 22.1 & 54.9 & 74.2 \\
Ours & & \textbf{2.07} & \textbf{33.8} & \textbf{85.0} & \textbf{98.1} & \textbf{76.8} & \textbf{99.6} & \textbf{100.0} & & 2.15 & \textbf{62.1} & 89.1 & 95.4 & \textbf{23.0} & \textbf{56.2} & \textbf{76.8} \\
\addlinespace[2pt]
AC+$\Omega^\dagger$ & \multirow{2}{*}{03} & 3.43 & 21.6 & 64.4 & 76.0 & 62.6 & \textbf{100.0} & \textbf{100.0} & \multirow{2}{*}{1-19} & 1.18 & \textbf{80.2} & 95.3 & 99.8 & 23.8 & 57.5 & 76.7 \\
Ours & & \textbf{2.32} & \textbf{31.5} & \textbf{80.8} & \textbf{94.1} & \textbf{94.9} & \textbf{100.0} & \textbf{100.0} & & \textbf{0.96} & 74.0 & \textbf{99.7} & \textbf{100.0} & \textbf{26.2} & \textbf{59.9} & \textbf{78.4} \\
\addlinespace[2pt]
AC+$\Omega^\dagger$ & \multirow{2}{*}{04} & 2.96 & \textbf{16.3} & 65.5 & 90.5 & \textbf{100.0} & \textbf{100.0} & \textbf{100.0} & \multirow{2}{*}{1-20} & \textbf{2.40} & \textbf{62.1} & \textbf{91.1} & \textbf{93.0} & \textbf{23.7} & \textbf{57.1} & 74.2 \\
Ours & & \textbf{2.68} & 0.0 & \textbf{73.9} & \textbf{98.1} & \textbf{100.0} & \textbf{100.0} & \textbf{100.0} & & 2.45 & 59.6 & 86.4 & 91.5 & 23.1 & 55.8 & \textbf{75.0} \\
\addlinespace[2pt]
AC+$\Omega^\dagger$ & \multirow{2}{*}{05} & 309.01 & 0.0 & 0.2 & 0.4 & 0.0 & 0.0 & 0.0 & \multirow{2}{*}{2-11} & \textbf{1.08} & \textbf{67.1} & \textbf{99.7} & \textbf{100.0} & \textbf{27.9} & \textbf{66.4} & \textbf{83.9} \\
Ours & & \textbf{0.93} & \textbf{69.8} & \textbf{100.0} & \textbf{100.0} & \textbf{93.3} & \textbf{100.0} & \textbf{100.0} & & 1.12 & 60.4 & 99.4 & 99.8 & 26.2 & 66.1 & 83.1 \\
\addlinespace[2pt]
AC+$\Omega^\dagger$ & \multirow{2}{*}{06} & 1.76 & 24.7 & 96.2 & \textbf{100.0} & 87.1 & \textbf{99.7} & \textbf{100.0} & \multirow{2}{*}{2-12} & 4.86 & 61.4 & 88.5 & 93.2 & \textbf{30.8} & 65.9 & 81.1 \\
Ours & & \textbf{1.62} & \textbf{34.6} & \textbf{100.0} & \textbf{100.0} & \textbf{91.9} & 99.0 & \textbf{100.0} & & \textbf{1.94} & \textbf{68.6} & \textbf{93.1} & \textbf{95.9} & 29.6 & \textbf{66.1} & \textbf{82.5} \\
\addlinespace[2pt]
AC+$\Omega^\dagger$ & \multirow{2}{*}{07} & 1.29 & 41.5 & \textbf{100.0} & \textbf{100.0} & 72.9 & 99.1 & \textbf{100.0} & \multirow{2}{*}{3-17} & 3.13 & 58.1 & 83.6 & 92.2 & 24.2 & 57.5 & 74.9 \\
Ours & & \textbf{1.22} & \textbf{42.7} & \textbf{100.0} & \textbf{100.0} & \textbf{83.8} & \textbf{100.0} & \textbf{100.0} & & \textbf{2.28} & \textbf{59.9} & \textbf{87.7} & \textbf{95.8} & \textbf{24.8} & \textbf{58.3} & \textbf{75.3} \\
\addlinespace[2pt]
AC+$\Omega^\dagger$ & \multirow{2}{*}{08} & 2.25 & 21.9 & 85.5 & 98.1 & 69.8 & 99.6 & \textbf{100.0} & \multirow{2}{*}{3-18} & \textbf{1.05} & 67.7 & \textbf{99.2} & \textbf{100.0} & 25.9 & 63.7 & 81.2 \\
Ours & & \textbf{1.84} & \textbf{37.7} & \textbf{90.7} & \textbf{100.0} & \textbf{82.6} & \textbf{100.0} & \textbf{100.0} & & 1.31 & \textbf{73.1} & 93.4 & \textbf{100.0} & \textbf{29.5} & \textbf{65.3} & \textbf{82.0} \\
\addlinespace[2pt]
AC+$\Omega^\dagger$ & \multirow{2}{*}{09} & 2.45 & 15.2 & 82.3 & 96.0 & 45.8 & 89.6 & 97.2 & \multirow{2}{*}{4-10} & 4.43 & 50.4 & 85.4 & 86.5 & 17.1 & 47.7 & 67.1 \\
Ours & & \textbf{1.93} & \textbf{17.9} & \textbf{91.0} & \textbf{100.0} & \textbf{69.6} & \textbf{100.0} & \textbf{100.0} & & \textbf{2.14} & \textbf{68.9} & \textbf{92.9} & \textbf{93.5} & \textbf{27.2} & \textbf{63.4} & \textbf{79.8} \\
\addlinespace[2pt]
AC+$\Omega^\dagger$ & \multirow{2}{*}{10} & 2.12 & 20.3 & 83.3 & \textbf{100.0} & 61.3 & \textbf{100.0} & \textbf{100.0} & \multirow{2}{*}{4-11} & 1.83 & \textbf{37.2} & 90.0 & 99.6 & 18.5 & 51.0 & \textbf{71.7} \\
Ours & & \textbf{1.55} & \textbf{37.8} & \textbf{97.1} & \textbf{100.0} & \textbf{90.9} & 99.5 & \textbf{100.0} & & \textbf{1.76} & 35.7 & \textbf{91.4} & \textbf{100.0} & \textbf{20.8} & \textbf{52.4} & 71.0 \\
\midrule
AC+$\Omega^\dagger$ & \multirow{2}{*}{Avg.} & 184.80 & 18.9 & 63.0 & 71.1 & 54.6 & 75.7 & 78.6 & \multirow{2}{*}{Avg.} & 2.16 & 59.5 & 93.3 & 96.3 & 23.3 & 57.4 & 75.9 \\
Ours & & \textbf{10.75} & \textbf{33.4} & \textbf{84.8} & \textbf{92.2} & \textbf{83.6} & \textbf{98.3} & \textbf{98.5} & & \textbf{1.63} & \textbf{65.1} & \textbf{93.8} & \textbf{97.4} & \textbf{25.4} & \textbf{59.9} & \textbf{77.9} \\
\bottomrule
\end{tabular}%
}
\vspace{-1mm}
\end{table*}